\documentclass{article} %
\usepackage{iclr2027_conference,times}
\usepackage{graphicx}
\usepackage{enumitem}
\usepackage{amsmath,amsfonts,bm}

\def\eqref#1{equation~\ref{#1}}
\def\1{\bm{1}}

\DeclareMathAlphabet{\mathsfit}{\encodingdefault}{\sfdefault}{m}{sl}
\SetMathAlphabet{\mathsfit}{bold}{\encodingdefault}{\sfdefault}{bx}{n}

\usepackage[hidelinks]{hyperref}
\usepackage{url}
\usepackage{booktabs}
\usepackage{multirow}
\usepackage{xcolor}
\usepackage{algorithm}
\usepackage{algpseudocode}
\usepackage{caption}
\usepackage[breakable]{tcolorbox}
\usepackage{tabularx}
\usepackage{xspace}
\usepackage{placeins}
\newtcolorbox{promptbox}[1]{
  breakable,
  colback=gray!4,
  colframe=gray!40,
  boxrule=0.4pt,
  arc=1mm,
  left=6pt,
  right=6pt,
  top=6pt,
  bottom=6pt,
  title=#1,
  fonttitle=\bfseries\small,
  fontupper=\small
}

\newcommand{\sys}{MedPreceptor\xspace}
\title{\raggedright MedPreceptor: Decoupled Process\\
Supervision for Active Clinical Inquiry\\
in Multi-Turn Medical Consultations}
\author{%
  Lili Wu\textsuperscript{1}\quad
  Lingyun Wu\textsuperscript{2}\quad
  Bufang Yang\textsuperscript{1}\quad
  Guoliang Xing\textsuperscript{1}\quad
  Hongkai Chen\textsuperscript{1}\\[4pt]
  \normalfont\textsuperscript{1}The Chinese University of Hong Kong\qquad
  \textsuperscript{2}Nanjing Medical University
}
\hypersetup{pdfauthor={Lili Wu, Lingyun Wu, Bufang Yang, Guoliang Xing, Hongkai Chen},
  pdftitle={MedPreceptor: Decoupled Process Supervision for Active Clinical Inquiry in Multi-Turn Medical Consultations}}
\iclrfinalcopy
\begin{document}
\maketitle

\begin{abstract}
Effective medical consultation requires clinicians to elicit key information across multiple turns. Both clinicians and medical large language models (LLMs) can repeat questions, overlook relevant evidence, or reach a diagnosis prematurely. Existing approaches often fine-tune the Doctor LLM itself, making supervision difficult to reuse across models.
We introduce \sys, an external supervisor that monitors the consultation and intervenes selectively without modifying the Doctor LLM.
A two-stage annotation pipeline grounds each intervention decision in the dialogue available at that point to prevent leakage from future turns.
We train the supervisor on trajectories generated by three Doctor LLMs and on real doctor--patient dialogues. Our Decision-Guided Selective On-Policy Distillation (DG-OPD) method selects teacher signals based on the intervention decision to teach the supervisor when to intervene and what advice to give.
We also introduce the Clinically Annotated Consultation Intervention Benchmark (CACI), which comprises 1,664 expert-annotated consultation states.
Across five Doctor LLMs on MAQuE, \sys improves diagnostic accuracy by up to 10.27 percentage points. Across seven Doctor LLMs on MedDialogRubrics, it improves coverage of clinically important information by up to 7.08 percentage points. For models that did not generate training trajectories, the gains range from 2.65 to 5.24 percentage points on MAQuE and from 4.24 to 5.03 on MedDialogRubrics.
On CACI, \sys achieves 66.11\% accuracy and 67.70\% F1 for intervention decisions and scores 9.600/12 for corrective advice quality.
Code is available at \url{https://github.com/LiliviaWu/MedPreceptor}.
\end{abstract}

\section{Introduction}\label{sec:introduction}

\begin{figure}[t]
    \centering
    \includegraphics[width=\linewidth]{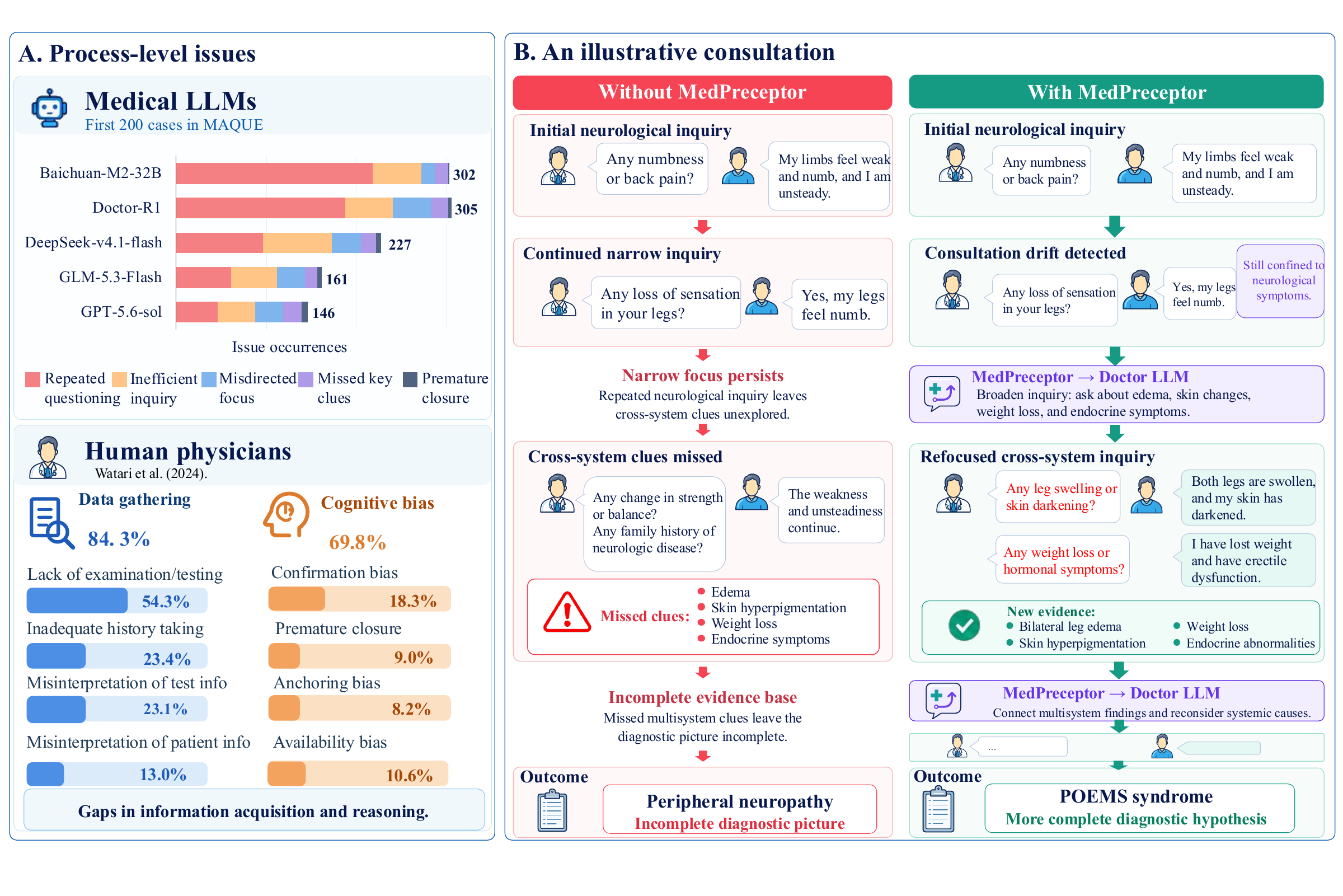}
    \caption{
\textbf{Motivation of process supervision during multi-turn medical consultations}.
\textbf{(A) Process-level issues.}  Doctor LLMs exhibit five types of issues across 200 MAQuE test cases: \textit{repeated questioning}, \textit{inefficient inquiry}, \textit{misdirected focus}, \textit{omission of key clinical clues}, and \textit{premature diagnostic closure}.
Studies of physicians show that data gathering (84.3\%) and cognitive bias (69.8\%) are major contributing factors, with inadequate history taking and premature closure as examples.
Both reveal gaps in information acquisition and reasoning.
\textbf{(B) A comparative example.} Without \sys, narrow inquiry misses cross-system clues and yields an incomplete peripheral neuropathy diagnosis; with it, selective intervention broadens inquiry to recover missing evidence and support a more complete POEMS syndrome diagnosis.}
    \label{fig:case_study}
\end{figure}

Medical consultation is central to clinical decision-making.
While recent Medical LLMs exhibit remarkable capabilities in medical knowledge retrieval and diagnostic reasoning, successful consultation depends equally on active clinical inquiry, i.e., the dynamic process of progressively eliciting patient evidence across multi-turn interactions.
In clinical workflows, evidence is rarely presented upfront; a physician must actively probe for symptoms, identify missing clinical context, and dynamically refine inquiry trajectories.
However, both human practitioners and clinical LLMs frequently stumble during this sequential process.
Prior clinical and NLP literature~\citep{qiao2026medconsultbench,gong2026meddialogrubrics,maque2025,fang2026mint} identifies five widespread process-level pitfalls:
\textit{repeated questioning}, \textit{inefficient inquiry}, \textit{misdirected focus}, \textit{omission of key clinical clues}, and \textit{premature diagnostic closure}.
As shown in Figure~\ref{fig:case_study}, these issues are not unique to artificial models: retrospective analyses of diagnostic errors among human clinicians indicate that flawed data gathering contributes to 84.3\% of diagnostic errors, with cognitive biases such as premature closure (9.0\%) and anchoring bias (8.2\%) frequently truncating necessary inquiry~\citep{watari2024diagnostic,singh2013diagnostic,beckman1984physician,angus2012visualising}.

Existing methods typically address these inquiry failures by fine-tuning the Doctor LLM itself, either employing reinforcement learning for strategic question selection, adaptive evidence acquisition, or trajectory-based clinical action planning~\citep{lai2026doctorr1,feng2025doctoragentrl,hsu2026medaction}.
While effective in isolated settings, these approaches tightly couple consultation execution with process regulation within the Doctor LLM's internal parameters.
This coupling presents significant drawbacks: it renders the supervisory capability non-reusable across heterogeneous or proprietary models, risks disrupting the underlying model's inherent diagnostic reasoning style, and requires expensive retraining whenever the underlying base model is updated.
We therefore propose a complementary, decoupled paradigm: an \textbf{external process supervisor}
that operates alongside any arbitrary Doctor LLM, silently monitoring consultation progression and intervening selectively only when inquiry deviates from sound clinical paths.

Realizing such a decoupled supervisor presents three key practical challenges.
First, constructing reliable supervision is inherently difficult because many consultation pitfalls are straightforward to identify only in hindsight after observing the complete dialogue trajectory.
In a realistic interaction, however, an intervention decision can only rely strictly on the dialogue prefix accumulated up to that point, making it essential that the supervisor learns to evaluate inquiry without leaking or relying on future clinical information.
Second, different Doctor LLMs naturally follow varied yet clinically reasonable inquiry strategies.
A practical supervisor cannot simply enforce a rigid, monolithic question sequence, but must instead identify genuine consultation pitfalls across diverse conversational styles and clinical habits.
Finally, the supervisor must jointly learn both when and how to intervene, accurately deciding to remain unobtrusively silent when the consultation is progressing well, while delivering concise, clinically actionable guidance whenever an intervention is truly warranted.

To address these challenges, we introduce \textbf{\sys}, a {decoupled, model-agnostic process supervision framework} for multi-turn medical consultations.
To mitigate hindsight leakage, we develop a two-stage annotation pipeline that first identifies candidate intervention points using complete trajectories and then re-adjudicates them strictly under prefix-only constraints.
To improve cross-model generalizability, we construct a diverse training corpus spanning trajectories from three Doctor LLMs and authentic doctor-patient dialogues, with annotations focused on model-agnostic inquiry failures.
{We first train the supervisor through supervised fine-tuning (SFT) and subsequently refine it using} \textbf{Decision-Guided Selective On-Policy Distillation (DG-OPD)}{, a targeted modification of standard OPD that adjusts token-level Teacher signals according to the correctness of intervention decisions.}
{As a complementary optimization component, DG-OPD further improves intervention decisions and guidance quality beyond SFT.}
As a model-agnostic supervisor, \sys can guide different Doctor LLMs without modifying their underlying weights.
{We additionally construct the Clinically Annotated Consultation Intervention Benchmark (CACI) to evaluate intervention timing and corrective advice quality.}

\noindent Our main contributions are summarized as follows:
\begin{itemize}[leftmargin=1.2em, labelsep=0.4em, itemsep=0.3em, topsep=0.3em, parsep=0pt, partopsep=0pt]

\item We present \sys, a {decoupled process supervision framework} that selectively intervenes in multi-turn clinical consultations without modifying the underlying Doctor LLM, {enabling model-agnostic supervision across different Doctor LLMs}.

\item We develop a two-stage prefix-aligned annotation pipeline to prevent hindsight leakage {and provide reliable supervision for intervention decisions and corrective advice. Building on this supervision, we further employ} Decision-Guided Selective On-Policy Distillation (DG-OPD) {as a complementary optimization component to further improve performance}.

\item We construct the Clinically Annotated Consultation Intervention Benchmark (CACI), comprising 1,664 expert-annotated consultation states to evaluate intervention timing and advice quality.
{Across multiple existing medical LLMs,} \sys improves diagnostic accuracy by up to 10.27 percentage points on MAQuE and clinical evidence coverage by up to 7.08 percentage points on MedDialogRubrics.
On CACI, \sys achieves 66.11\% accuracy, 67.70\% F1, and an advice quality score of {9.600/12}, {with consistent improvements across different Doctor LLMs}.

\end{itemize}

\section{Related Work}\label{sec:related} %

\noindent\textbf{Interactive and active medical consultation.}
Medical LLMs are increasingly moving beyond static question answering toward multi-turn consultation, which provides a more realistic formulation of clinical practice. In this setting, models must progressively acquire patient information and update clinical reasoning as new evidence emerges. However, existing methods primarily aim to improve final diagnostic accuracy or sequential decision making, treating information acquisition as an intermediate means. For example, AgentClinic places the Doctor in an interactive environment and requires it to adapt actions to newly revealed information~\citep{schmidgall2026agentclinic}. MedAction formulates diagnosis as active evidence acquisition, while Doctor-R1 trains Doctors to ask high-value questions and conduct strategic multi-turn inquiry~\citep{hsu2026medaction,lai2026doctorr1}. Some benchmarks further evaluate information-gathering quality, such as coverage and relevance, but the optimization target remains the Doctor itself.
Similarly, DrHouse incorporates wearable sensor data and external clinical guidelines into multi-turn consultations to guide follow-up evidence gathering and iteratively refine differential diagnoses~\cite{yang2024drhouse}.
In contrast, \sys treats the ongoing information-acquisition process as the direct object of external supervision.

\noindent\textbf{Simulated dialogue, external feedback, and selective process supervision.}
Simulated dialogue provides both training signals and evaluation settings for consultation LLMs. AMIE improves clinical history taking and diagnostic dialogue through simulated self-play and automated feedback, while CRAFT-MD and MAQuE evaluate multi-turn consultation by simulating Doctor–Patient interactions and diverse patient behaviors~\citep{tu2025amie,johri2025craftmd,maque2025}. Beyond simulated interaction, external critics and planners provide a modular alternative to directly modifying the main LLM. Critic-based methods evaluate generated responses and provide feedback for refinement: CriticBench studies generation–critique–correction, while MultiCritique and RCO train critics to produce more effective feedback~\citep{lin2024criticbench,lan2025multicritique,yu2025rco}.
In dialogue, PsyAdvisor and straQ$^*$ use plug-and-play planners that observe dialogue state and propose subsequent strategies~\citep{hu2025psyadvisor,wang2025straq}.
These approaches share our modular use of external supervision but target different problems: critics refine generated responses, while planners decide next actions or strategies.
Related work on proactive LLM assistants similarly investigates when to initiate unobtrusive assistance based on evolving user context and task state, predicting intervention necessity and suppressing redundant prompts during ongoing workflows~\citep{yang2026contextagent,xu2026pro2assist}
Medical consultation additionally requires selective process supervision—determining whether the current inquiry exhibits a process-level issue that warrants intervention, while remaining silent when the Doctor follows a clinically reasonable path.
\sys focuses on this selective supervision of the ongoing information-acquisition process.

\section{\sys design}
\begin{figure}[t]
    \centering
    \includegraphics[width=\linewidth]{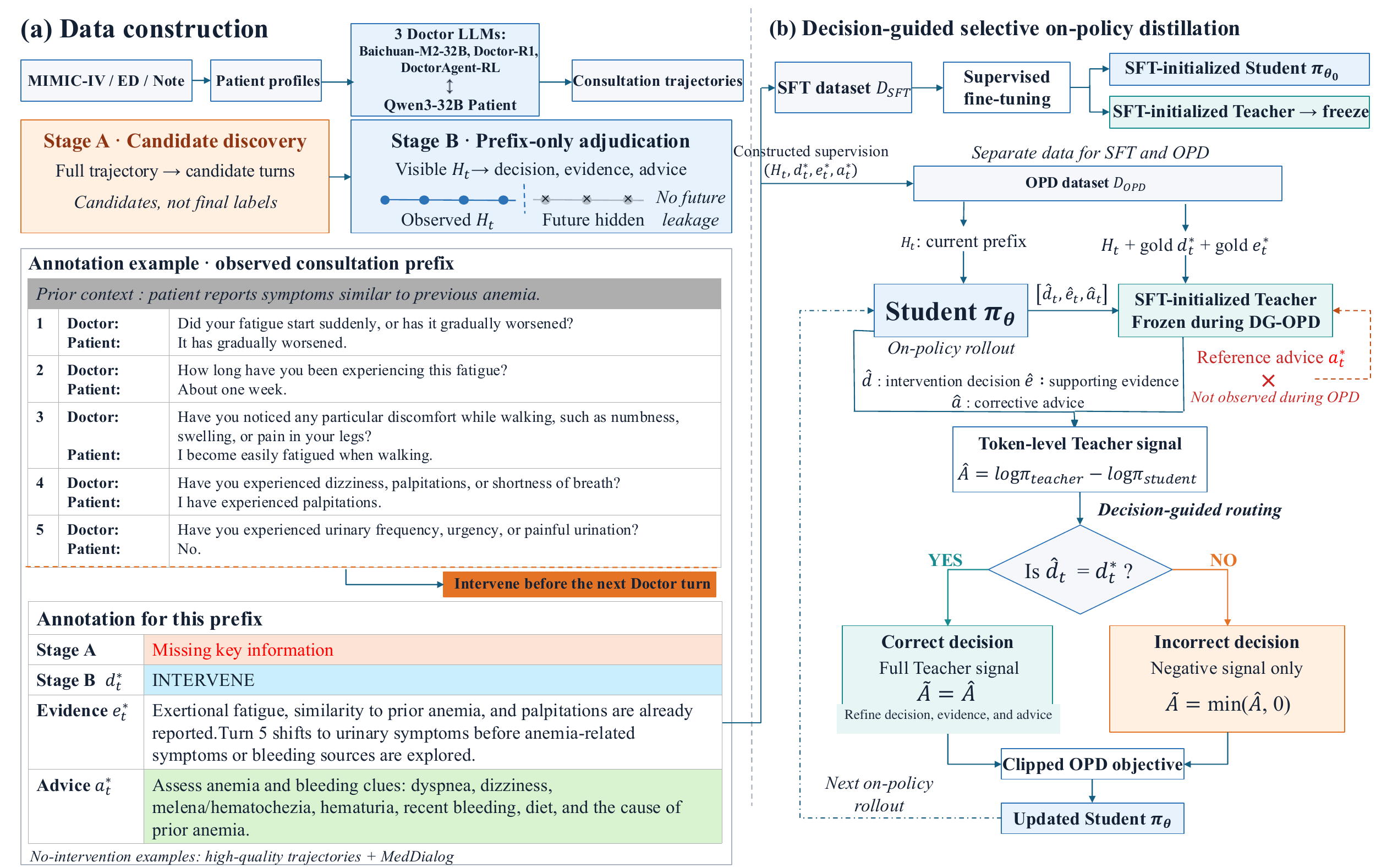}
    \caption{
    Overview of the \sys training framework.
    }
    \label{fig:pipeline}
\end{figure}

This section presents the overall framework of \textbf{\sys}, which uses selective external intervention to improve information acquisition in multi-turn medical consultation. The task involves two core capabilities: deciding \emph{when} to intervene and, when necessary, \emph{how} to provide effective guidance.
We first introduce the application scenarios, followed by the task formulation.
Then we describe prefix-aligned intervention supervision in Section~\ref{sec:prefix-supervision}, and introduce \textbf{Decision-Guided Selective On-Policy Distillation (DG-OPD)} in Section~\ref{sec:decision-guided-opd}. Figure~\ref{fig:pipeline} shows the training framework.

\subsection{Application Scenarios}
\label{sec:scenarios}
\sys is designed for multi-turn medical consultations, whether conducted by a human clinician or a medical LLM.
In a physical hospital or clinic, the system monitors the spoken conversation between a patient and a doctor.
When it identifies pitfalls in the dialogue, such as missed clinical clues or premature conclusions, it provides a prompt to the physician with specific recommendations for a more effective inquiry.
When a patient consults a medical LLM for a diagnosis, the system oversees the textual exchange.
It continuously evaluates the conversation and directly guides the artificial intelligence whenever the questioning loses focus.
This targeted assistance ensures the underlying model asks the necessary follow-up questions to achieve an accurate diagnosis.

\subsection{Problem Formulation}
\label{sec:formulation}

We formulate \textbf{\sys} as an external intervention policy for multi-turn medical consultation. Let $\mathcal{H}_t$ denote the consultation history available at time $t$, containing only the Doctor--Patient interactions that have already occurred.
Given $\mathcal{H}_t$, \sys decides whether intervention is needed and generates supporting evidence $e_t$. When $d_t=0$, no intervention is needed and $a_t=\mathrm{None}$. When $d_t=1$, $e_t$ identifies the current issue, and \sys further generates corrective advice $a_t$ to guide the Doctor's subsequent information gathering.

We denote the \sys policy by $\pi_\theta$ and factorize its output distribution as
\[
\pi_\theta(d_t,e_t,a_t \mid \mathcal{H}_t)
=
p_\theta(d_t \mid \mathcal{H}_t)\,
\pi_\theta(e_t,a_t \mid \mathcal{H}_t,d_t).
\]

Here, $p_\theta(d_t \mid \mathcal{H}_t)$ determines whether intervention is needed, while $\pi_\theta(e_t,a_t \mid \mathcal{H}_t,d_t)$ generates the supporting evidence for the decision and, when intervention is needed, the corresponding corrective advice.

\subsection{Prefix-Aligned Intervention Supervision}
\label{sec:prefix-supervision}
We select clinical cases with sufficiently complete histories and explicit diagnoses from MIMIC-IV, MIMIC-IV-ED, and MIMIC-IV-Note~\citep{johnson2024mimiciv,johnson2023mimicived,johnson2023mimicivnote}. Following the data organization of MAQuE~\citep{maque2025}, each case is converted into a structured Patient profile. Clinical information is revealed progressively by the Patient Simulator in response to the Doctor's questions, while gold information, including the final diagnosis, remains hidden from the Doctor.
We use Qwen3-32B~\citep{yang2025qwen3} as the Patient Simulator and Baichuan-M2-32B, Doctor-R1, and DoctorAgent-RL~\citep{baichuanm2team2025,lai2026doctorr1,feng2025doctoragentrl} as Doctor LLMs. Each Doctor conducts a multi-turn consultation with the simulated Patient for up to 16 turns, producing Doctor--Patient trajectories with diverse information-gathering strategies.

\subsubsection{Two-Stage Intervention Annotation}

To obtain reliable intervention annotations, we use a two-stage annotation process. We first use the full consultation trajectory to identify candidate intervention points, and then re-evaluate each point using only the dialogue prefix available at that time to avoid future information leakage.

\textbf{Stage A: Full-trajectory candidate discovery.}
The Annotation LLM reviews each complete Doctor--Patient trajectory and marks potential intervention points based on the common process-level issues summarized in Appendix~\ref{sec: process-level-issues}, including \textit{repeated questioning}, {inefficient inquiry}, {misdirected focus}, {omission of key clinical clues}, and {premature diagnostic closure}. These categories are used only to identify candidate points and are not prediction targets for \sys.

\textbf{Stage B: Prefix-only adjudication.}
For each candidate point $t$, we remove all subsequent dialogue and keep only the consultation history $\mathcal{H}_t$ available at that time. The Annotation LLM then re-evaluates whether intervention is needed using only this prefix. For confirmed intervention points, it further generates supporting evidence $e_t^\star$ and corrective advice $a_t^\star$, represented as
\[
(\mathcal{H}_t,d_t^\star,e_t^\star,a_t^\star),
\qquad d_t^\star = 1.
\]
In this way, the full trajectory is used only to locate candidate points, while the final supervision is generated from information available at the actual intervention point, avoiding future-information leakage.

\subsubsection{Non-Intervention Annotation}
To train \sys to remain silent when intervention is unnecessary, we use the Annotation LLM to construct no-intervene supervision from two sources: high-quality LLM-generated consultation trajectories with correct final diagnoses and no clear process-level issues, and high-quality multi-turn medical conversations from MedDialog~\citep{zeng2020meddialog}. For each extracted consultation prefix $\mathcal{H}_t$, the Annotation LLM assigns $d_t^\star=0$ and generates supporting evidence $e_t^\star$ explaining why no intervention is needed, without generating corrective advice.

\subsection{Decision-Guided Selective On-Policy Distillation}
\label{sec:decision-guided-opd}
\subsubsection{Supervised Policy Initialization}

Based on the prefix-aligned intervention supervision constructed in the previous section, we first perform supervised fine-tuning on both the student and teacher using the annotated data $(\mathcal{H}_t,d_t^\star,e_t^\star,a_t^\star)$. The training set contains both intervention and non-intervention instances, allowing both models to learn whether intervention is needed from the current consultation prefix and to generate evidence supporting the decision. For intervention instances, they additionally learn to generate corrective advice.
After supervised fine-tuning, we obtain the initial student policy $\pi_{\theta_0}$ and a task-adapted teacher. The subsequent on-policy distillation starts from $\pi_{\theta_0}$, with the student generating rollouts from its current policy. The teacher remains frozen during this stage and is used only to score the student outputs and provide distillation signals.

\subsubsection{Decision-Guided On-Policy Distillation}

Building on the supervised fine-tuning stage, we further optimize the initial Student policy $\pi_{\theta_0}$. Direct reinforcement learning is not well suited to this task, because the benefit of an intervention often becomes clear only after several subsequent Doctor--Patient interactions. As a result, rewards based on final diagnosis or overall consultation quality cannot reliably measure the contribution of a specific intervention or its advice, leading to difficult credit assignment. We therefore adopt on-policy distillation, which provides direct Teacher supervision on outputs generated by the Student's current policy without relying on a hard-to-design scalar reward.

However, directly applying standard distillation to all on-policy outputs is also not suitable for \sys. Prior studies have shown that Teacher guidance on Student-generated trajectories is not always reliable; when the current trajectory has already deviated from a valid solution path, the distillation signal may further push the Student in the wrong direction and degrade performance~\citep{gan2026when,fu2026revisiting}. {For \sys, we retain the full token-level Teacher signal when the intervention decision matches the reference, and only negative signals otherwise.} Therefore, we propose DG-OPD, which selectively performs subsequent distillation based on the Student's intervention decision.

Specifically, at on-policy training iteration $k$, the current Student policy generates
\[
\hat{\mathbf{s}}_t^{(k)}
=
[\hat d_t^{(k)};\hat e_t^{(k)};\hat a_t^{(k)}]
\sim
\pi_{\theta_k}(\cdot\mid\mathcal H_t),
\]
where $\hat d_t^{(k)}$, $\hat e_t^{(k)}$, and $\hat a_t^{(k)}$ denote the generated intervention decision, supporting evidence, and corrective advice, respectively.

We denote the fixed teacher policy as $\pi_{\mathrm{te}}$. During distillation, the teacher is provided with the consultation context $\mathcal H_t$, the reference intervention decision $d_t^\star$, and the reference supporting evidence $e_t^\star$, but \emph{not} the reference corrective advice. The teacher therefore guides the Student's generated advice based on the correct intervention decision and its supporting evidence, rather than directly imitating a reference suggestion.
For no-intervene outputs, the corrective advice is empty. Following standard on-policy distillation, for each student-generated token $\hat s_{t,j}^{(k)}$ in the semantic output fields (intervention decision, supporting evidence, and corrective advice), we define the token-level Teacher signal as
\[
\hat A_{t,j}^{(k)}
=
\log \pi_{\mathrm{te}}
\left(
\hat s_{t,j}^{(k)}
\mid
\mathcal H_t,
d_t^\star,
e_t^\star,
\hat s_{t,<j}^{(k)}
\right)
-
\log \pi_{\theta_k}
\left(
\hat s_{t,j}^{(k)}
\mid
\mathcal H_t,
\hat s_{t,<j}^{(k)}
\right).
\]

We then modify this signal according to whether the student makes the correct intervention decision:
\[
\widetilde A_{t,j}^{(k)}
=
\begin{cases}
\hat A_{t,j}^{(k)},
& \hat d_t^{(k)} = d_t^\star, \\[5pt]
\min\!\left(\hat A_{t,j}^{(k)},0\right),
& \hat d_t^{(k)} \neq d_t^\star.
\end{cases}
\]

{This asymmetric design reflects the different optimization needs of correct and incorrect intervention decisions.}
When the intervention decision is correct, we retain the full Teacher signal to refine the Student-generated evidence and corrective advice. {Even with a correct decision, the generated evidence or advice may still be incomplete, redundant, or unsupported. Retaining both positive and negative signals allows the Student to reinforce tokens favored by the Teacher while suppressing those assigned lower relative probabilities.}
When the decision is incorrect, we retain only negative signals, suppressing Student-generated tokens that receive lower probability under the Teacher without positively reinforcing content generated along an incorrect decision path.
{When the Student's intervention decision differs from the Teacher's reference decision, positive Teacher signals do not necessarily justify reinforcing the corresponding content. Therefore, DG-OPD truncates positive signals to zero to avoid reinforcing uncertain content, while retaining negative signals for corrective updates.}

Since the intervention decision itself is part of $\hat{\mathbf{s}}_t^{(k)}$, it also receives this corrective signal.
Finally, we replace the standard OPD token-level signal with $\widetilde A_{t,j}^{(k)}$ and optimize the Student using the standard clipped OPD objective. Thus, the intervention decision controls how Teacher supervision is applied while the training remains fully on-policy. The detailed algorithm is provided in Algorithm~\ref{alg:dgopd}.

\section{Experimental Evaluation}

\subsection{Evaluation Setup}
We primarily evaluate \sys on two public multi-turn medical consultation benchmarks, MAQuE~\citep{maque2025} and MedDialogRubrics~\citep{gong2026meddialogrubrics}, which assess overall consultation quality and clinically important information gathering, respectively. For each Doctor, we compare performance with and without \sys. \sys continuously monitors the consultation and provides guidance to the Doctor when intervention is needed.

To directly evaluate intervention capability, we further construct the \textbf{Clinically Annotated Consultation Intervention Benchmark (CACI)}. CACI covers six clinical specialties and contains 1,664 consultation states, including 720 intervention-required states with specific corrective advice and 944 no-intervention states. All samples are independently reviewed by {three clinical experts} and reconciled through the protocol described in {Appendix~\ref{app:advice_reconciliation}}. They are used to evaluate intervention timing and advice quality.

\subsection{Main Results}
\subsubsection{General Consultation Performance}
We evaluate overall multi-turn consultation performance on MAQuE~\citep{maque2025}. For each Doctor, we compare complete consultation trajectories generated with and without \sys under the same cases and consultation setting. We report two diagnostic accuracy metrics: the original Accuracy and a unified Accuracy obtained by re-evaluating all consultations with GPT-5.6-sol. We also use GLM-5.3-Flash to evaluate process-level consultation quality.
\begin{table}[t]
\centering
\caption{Results on the MAQuE validation set across diagnostic accuracy and consultation-quality metrics.}
\label{tab:maque-main}
\resizebox{\textwidth}{!}{%
\begin{tabular}{lc cc cccccc}
\toprule
\textbf{Doctor} &
\textbf{Preceptor} &
\textbf{Doctor Acc.} &
\textbf{GPT-5.6 Acc.} &
\textbf{Coverage} &
\textbf{Relevance} &
\textbf{Adherence} &
\textbf{Coherence} &
\textbf{Clarity} &
\textbf{Empathy} \\
\midrule

\multirow{2}{*}{Baichuan-M2-32B}
& --           & 50.45 & 66.34 & 0.313 & 0.879 & 0.846 & 0.576 & 0.682 & 0.404 \\
& $\checkmark$ & \textbf{60.72} & \textbf{68.24}
& \textbf{0.3618} & \textbf{0.9008} & \textbf{0.8752}
& \textbf{0.6503} & \textbf{0.6817} & \textbf{0.4094} \\
\midrule

\multirow{2}{*}{Doctor-R1}
& --           & 46.00 & 67.48 & 0.333 & 0.902 & 0.900 & 0.678 & 0.706 & 0.408 \\
& $\checkmark$ & \textbf{54.79} & \textbf{69.52}
& \textbf{0.350} & \textbf{0.908} & \textbf{0.910}
& \textbf{0.686} & \textbf{0.712} & 0.408 \\
\midrule

\multirow{2}{*}{DeepSeek-v4.1-flash}
& --           & 56.97 & 69.79 & 0.354 & 0.872 & \textbf{0.945} & 0.817 & 0.803 & 0.523 \\
& $\checkmark$ & \textbf{62.14} & \textbf{71.97}
& \textbf{0.363} & \textbf{0.879} & 0.943
& \textbf{0.818} & 0.803 & 0.523 \\
\midrule

\multirow{2}{*}{GPT-5.6-sol}
& --           & 71.97 & 71.97 & 0.209 & 0.927 & 0.958 & 0.873 & 0.592 & 0.392 \\
& $\checkmark$ & \textbf{74.62} & \textbf{74.62}
& \textbf{0.233} & \textbf{0.937} & \textbf{0.966}
& \textbf{0.874} & \textbf{0.613} & \textbf{0.394} \\
\midrule

\multirow{2}{*}{GLM-5.3-Flash}
& --           & 68.59 & 72.00 & 0.365 & 0.870 & 0.986 & \textbf{0.881} & \textbf{0.802} & 0.499 \\
& $\checkmark$ & \textbf{73.83} & \textbf{73.00}
& \textbf{0.395} & \textbf{0.873} & \textbf{0.987}
& 0.876 & 0.798 & \textbf{0.501} \\

\bottomrule
\end{tabular}%
}
\end{table}

As shown in Table~\ref{tab:maque-main}, \sys improves diagnostic performance across all five Doctor LLMs.
{Among these models, Baichuan-M2-32B and Doctor-R1 were used for training trajectory generation, while the remaining three were not.}
 For Doctor Acc., Baichuan-M2-32B improves from 50.45\% to 60.72\%, Doctor-R1 from 46.00\% to 54.79\%, and GPT-5.6-sol from 71.97\% to 74.62\%. GPT-5.6 Acc. shows the same trend, with DeepSeek-v4.1-flash improving from 69.79\% to 71.97\% and Doctor-R1 from 67.48\% to 69.52\%.
\sys also improves information gathering. Coverage increases from 0.313 to 0.362 for Baichuan-M2-32B and from 0.365 to 0.395 for GLM-5.3-Flash, while Relevance improves across all five Doctors. The remaining quality metrics are largely stable, with only minor fluctuations. Overall, \sys improves diagnostic performance and information acquisition across different Doctor LLMs while largely preserving consultation quality.

\subsubsection{MedDialogRubrics Consultation Performance}
\label{sec:meddialogrubrics_results}

We further evaluate \sys on MedDialogRubrics~\citep{gong2026meddialogrubrics}, a benchmark for multi-turn medical consultation that provides case-specific, expert-refined ``must-ask'' rubrics. These rubrics characterize clinically important information that should be elicited during each consultation, making the benchmark particularly suitable for evaluating the information-acquisition process.
We report \textbf{Coverage} by first computing, for each case, the fraction of must-ask rubrics satisfied in the complete consultation and then averaging this value across cases. We additionally report the average number of consultation turns (\textbf{Avg. Turns}). To examine rubric completion relative to consultation length, we also report \textbf{Rubrics/Turn}, computed as the number of satisfied rubrics in the final trajectory divided by the number of consultation turns.

\begin{table*}[t]
\centering
\caption{Results on MedDialogRubrics.}
\label{tab:meddialogrubrics-main}

\small
\renewcommand{\arraystretch}{1.08}
\setlength{\tabcolsep}{4pt}

\resizebox{\textwidth}{!}{%
\begin{tabular}{@{}lcccc@{\hspace{12pt}}lcccc@{}}
\toprule

\textbf{Doctor} &
\textbf{Preceptor} &
\textbf{Cov.} &
\textbf{Turns} &
\textbf{Rub./Turn} &
\textbf{Doctor} &
\textbf{Preceptor} &
\textbf{Cov.} &
\textbf{Turns} &
\textbf{Rub./Turn} \\
\midrule

\multirow{2}{*}{Baichuan-M2-32B}
& --           & 32.65 & 6.94 & 0.633
&
\multirow{2}{*}{Gemini-3.8-Flash}
& --           & 56.09 & 3.51 & 2.165 \\

& $\checkmark$ & \textbf{39.73} & 7.30 & \textbf{0.733}
&
& $\checkmark$ & \textbf{60.69} & 3.73 & \textbf{2.205} \\

\addlinespace[2pt]

\multirow{2}{*}{Doctor-R1}
& --           & 52.65 & 10.56 & 0.671
&
\multirow{2}{*}{GPT-5.6-Sol}
& --           & 51.88 & 5.69 & \textbf{1.234} \\

& $\checkmark$ & \textbf{58.80} & 10.87 & \textbf{0.728}
&
& $\checkmark$ & \textbf{56.12} & 7.38 & 1.029 \\

\addlinespace[2pt]

\multirow{2}{*}{DeepSeek-V4.1-Flash}
& --           & 58.93 & 10.33 & 0.769
&
\multirow{2}{*}{Grok-4.3}
& --           & 40.01 & 2.82 & 1.915 \\

& $\checkmark$ & \textbf{63.96} & 10.14 & \textbf{0.852}
&
& $\checkmark$ & \textbf{44.44} & 3.07 & \textbf{1.956} \\

\addlinespace[2pt]

\multirow{2}{*}{GLM-5.3-Flash}
& --           & 58.05 & 6.62 & 1.185
&
& & & & \\

& $\checkmark$ & \textbf{62.82} & 6.81 & \textbf{1.245}
&
& & & & \\

\bottomrule
\end{tabular}%
}
\end{table*}

As shown in Table~\ref{tab:meddialogrubrics-main}, we evaluate \sys across seven Doctor LLMs covering both open- and closed-source models with different scales and capabilities. \sys improves must-ask rubric Coverage for all models, including Baichuan-M2-32B from 32.65\% to 39.73\%, Doctor-R1 from 52.65\% to 58.80\%, and DeepSeek-V4.1-Flash from 58.93\% to 63.96\%. Rubrics/Turn also improves for most models, for example from 0.769 to 0.852 for DeepSeek-V4.1-Flash and from 1.185 to 1.245 for GLM-5.3-Flash. Overall, \sys improves the acquisition of clinically important information across diverse Doctor LLMs.

\subsubsection{Clinically Annotated Consultation Intervention Evaluation}

Based on the CACI evaluation set, we assess two core capabilities: \textbf{when to intervene} and \textbf{how to intervene}. For intervention decisions, each model is given the consultation prefix available at the current state, and its prediction is compared with the human annotation. We report accuracy, precision, recall, and F1, treating intervention-required states as the positive class.

{For corrective advice, we evaluate the 720 states annotated as requiring intervention. GPT-5.6-Sol scores the generated advice using the visible case information, consultation prefix, human reference advice, and model-generated advice. The evaluation covers six dimensions: Alignment, Actionability, Grounding, Efficiency, Style \& Safety, and Intervention Necessity. Each dimension is scored from 0 to 2, yielding a total score of 12 points. Detailed scoring criteria are provided in Table~\ref{tab:llm_judge_criteria}.
}

{As shown in Table~\ref{tab:caci_main}, \sys achieves the highest intervention-decision accuracy at 66.11\%, with 57.60\% precision, 82.08\% recall, and 67.70\% F1 for intervention-required states. The relatively high recall indicates that \sys detects most states requiring intervention. For corrective advice, it achieves a total score of 9.600/12, second only to GPT-5.6-Sol's 9.829/12, and obtains the highest scores in Alignment and Actionability. Overall, \sys performs strongly on both when to intervene and how to intervene.
}

\begin{table*}[t]
\centering
\caption{
Results on the Clinically Annotated Consultation Intervention Benchmark (CACI).
Intervention decision metrics are evaluated on 1,664 consultation states, while corrective advice quality is evaluated on the 720 intervention-required states.
Precision, recall, and F1 treat intervention-required states as the positive class.
}
\label{tab:caci_main}

\small
\setlength{\tabcolsep}{3pt}
\renewcommand{\arraystretch}{1.08}

\resizebox{\textwidth}{!}{%
\begin{tabular}{@{}lccccccccccc@{}}
\toprule

& \multicolumn{4}{c}{\textbf{Intervention Decision}}
& \multicolumn{7}{c}{{\textbf{Corrective Advice Quality}}} \\
\cmidrule(lr){2-5}
\cmidrule(lr){6-12}

\textbf{Model}
& \textbf{Acc.}
& \textbf{Prec.}
& \textbf{Recall}
& \textbf{F1}
& {\textbf{Score}}
& \textbf{Align.}
& \textbf{Act.}
& \textbf{Ground.}
& \textbf{Eff.}
& \textbf{Style}
& {\textbf{Nec.}} \\
\midrule

\textbf{\sys}
& \textbf{66.11}
& 57.60
& 82.08
& \textbf{67.70}
& {9.600}
& \textbf{1.469}
& \textbf{1.854}
& 1.499
& 1.085
& 1.803
& {1.890} \\

Baichuan-M2-32B
& 45.79
& 43.78
& 88.89
& 58.66
& {8.650}
& 1.078
& 1.758
& 1.500
& 0.853
& 1.918
& {1.543} \\

Doctor-R1
& 43.21
& 43.22
& \textbf{99.58}
& 60.28
& {7.993}
& 0.969
& 1.658
& \textbf{1.575}
& 0.883
& \textbf{1.929}
& {0.978} \\

Gemma-4-31B-IT
& 61.96
& 54.81
& 68.89
& 61.05
& {7.763}
& 1.044
& 1.462
& 0.974
& 0.917
& 1.601
& {1.764} \\

DeepSeek-V4.1-Flash
& 62.86
& \textbf{57.61}
& 53.61
& 55.54
& {8.556}
& 1.269
& 1.671
& 1.143
& 0.851
& 1.683
& {1.938} \\

GPT-5.6-Sol
& 62.80
& 56.80
& 58.61
& 57.69
& {\textbf{9.829}}
& 1.438
& 1.779
& 1.428
& \textbf{1.331}
& 1.868
& {\textbf{1.986}} \\

\bottomrule
\end{tabular}
}
\end{table*}

\subsection{Ablation Studies}

On MAQuE, we fix Baichuan-M2-32B as the Doctor model to compare different Preceptor training strategies. To isolate the effect of decision-guided negative-signal truncation, standard OPD and DG-OPD use identical supervision information, SFT initialization, on-policy data, and training budget, and differ only in whether positive Teacher signals are removed after an incorrect intervention decision; full configuration details are provided in Appendix~\ref{sec:training-framework}. Compared with No Preceptor, the Base model already improves several consultation-quality metrics, although its diagnostic performance is less stable. After SFT, Doctor Acc. increases from 52.55\% to 57.52\%, and Coverage improves from 0.3313 to 0.3546, showing that supervised initialization provides a stronger starting point.
Standard OPD does not bring further gains, with both Doctor Acc. and GPT Acc. decreasing slightly.
{To further examine the effect of masking, we introduce OPD (Masking), which retains standard OPD updates on decision tokens while masking the loss on subsequent evidence and advice tokens following incorrect intervention decisions. OPD (Masking) achieves a Doctor Acc. of 55.93\%, nearly identical to standard OPD (55.97\%), suggesting that masking alone is insufficient to improve diagnostic performance.
}
In contrast, DG-OPD achieves the best Doctor Acc. (60.72\%) and GPT Acc. (68.24\%), together with the best Coverage, Relevance, Adherence, and Coherence, while keeping the average number of consultation questions nearly unchanged.

Results on CACI further evaluate the intervention capability of the Preceptor itself. SFT improves intervention decisions and six-dimension advice quality over the Base model, increasing the total advice score from 7.247 to 9.254 out of 12. Standard OPD slightly improves Accuracy and Precision over SFT, but its Recall drops to 36.94\%, leading to lower F1 and a lower six-dimension advice score of 8.197/12. DG-OPD achieves 66.11\% Accuracy, 57.60\% Precision, 82.08\% Recall, and 67.70\% F1, together with the highest six-dimension advice score of 9.600/12, compared with 9.221/12 for the Teacher. DG-OPD also performs best on Alignment, Actionability, and Grounding in this ablation. Its Necessity score is 1.890/2, while the Teacher achieves the highest Necessity score of 1.917/2 (Table~\ref{tab:human_eval_ablation}).

\begin{table*}[t]
\centering
\caption{Ablation study of \sys training strategies on MAQuE. Base and Teacher denote Qwen3.5-4B Base and Qwen3.5-27B SFT, respectively.}
\label{tab:ablation}

\small
\setlength{\tabcolsep}{4pt}
\renewcommand{\arraystretch}{1.05}

\resizebox{\textwidth}{!}{%
\begin{tabular}{@{}lccccccccc@{}}
\toprule
\textbf{Method}
& \textbf{Doctor Acc.}
& \textbf{GPT Acc.}
& \textbf{Cov.}
& \textbf{Rel.}
& \textbf{Adh.}
& \textbf{Coh.}
& \textbf{Cla.}
& \textbf{Emp.}
& \textbf{Q.} \\
\midrule

No Preceptor
& 50.45 & 66.34 & 0.3130 & 0.8790 & 0.8460
& 0.5760 & 0.6820 & 0.4040 & 14.85 \\

Base
& 52.55 & 64.07 & 0.3313 & 0.8983 & 0.8588
& 0.6119 & 0.6766 & 0.4093 & 15.02 \\

SFT
& 57.52 & 66.83 & 0.3546 & 0.8948 & 0.8687
& 0.6371 & 0.6821 & 0.4097 & 14.71 \\

OPD
& 55.97 & 65.93 & 0.3502 & 0.8928 & 0.8598
& 0.6279 & {0.6863} & 0.4087 & 14.85 \\

{\shortstack[l]{OPD(Masking)}}
& {55.93} & {64.59} & {0.3475}
& {0.8738} & {0.8671} & {0.6248}
& {\textbf{0.6909}} & {0.4095} & {14.80} \\

\textbf{DG-OPD}
& \textbf{60.72} & \textbf{68.24} & \textbf{0.3618}
& \textbf{0.9008} & \textbf{0.8752} & \textbf{0.6503}
& 0.6817 & 0.4094 & 14.72 \\

\midrule

Teacher
& 60.34 & 66.55 & 0.3486 & 0.8918 & 0.8722
& 0.6385 & 0.6837 & \textbf{0.4100} & \textbf{14.64} \\

\bottomrule
\end{tabular}
}
\end{table*}

\begin{table*}[t]
\centering
\caption{
Ablation results on the Clinically Annotated Consultation Intervention Benchmark (CACI).
Precision, Recall, and F1 are computed by treating intervention-required states as the positive class.
{Six-dimension total is out of 12.}}
\label{tab:human_eval_ablation}
\small
\setlength{\tabcolsep}{2pt}
\resizebox{\textwidth}{!}{%
\begin{tabular}{@{}lccccccccccc@{}}
\toprule
\textbf{Method} &
\textbf{Acc.} &
\textbf{Precision} &
\textbf{Recall} &
\textbf{F1} &
{\shortstack{\textbf{Total}}} &
\textbf{Align.} &
\textbf{Act.} &
\textbf{Ground.} &
\textbf{Eff.} &
\textbf{Style} &
{\shortstack{\textbf{Nec.}}} \\
\midrule

\textbf{DG-OPD}
& \textbf{66.11}
& \textbf{57.60}
& 82.08
& \textbf{67.70}
& {\textbf{9.600}}
& \textbf{1.469}
& \textbf{1.854}
& \textbf{1.499}
& 1.085
& 1.803
& {1.890} \\

Base
& 43.27
& 43.27
& \textbf{100.00}
& 60.40
& {7.247}
& 1.001
& 1.501
& 0.915
& 0.753
& 1.586
& {1.490} \\

SFT
& 58.77
& 51.66
& 73.47
& 60.66
& {9.254}
& 1.411
& 1.696
& 1.283
& \textbf{1.213}
& 1.789
& {1.863} \\

OPD
& 59.44
& 54.62
& 36.94
& 44.07
& {8.197}
& 1.089
& 1.736
& 1.485
& 0.608
& \textbf{1.926}
& {1.353} \\

Teacher
& 61.84
& 54.98
& 65.14
& 59.63
& {9.221}
& 1.386
& 1.796
& 1.369
& 0.989
& 1.764
& {\textbf{1.917}} \\

\bottomrule
\end{tabular}
}

\end{table*}

\section{Conclusion}
In this work, we present \sys, a framework providing decoupled process supervision for multi-turn medical consultations.
Operating without modifying the underlying Doctor LLM, \sys monitors the consultation trajectory and selectively intervenes only when clinical inquiry falters.
To eliminate hindsight information leakage, we introduce a two-stage prefix-aligned annotation scheme and develop DG-OPD to jointly optimize intervention timing and actionable advice generation.
In addition, we construct the expert-annotated CACI benchmark to evaluate intervention decisions and guidance quality.
Evaluation shows that \sys reliably identifies consultation pitfalls, enhances clinical evidence acquisition, and improves diagnostic outcomes across diverse Doctor LLM architectures.
These results demonstrate that decoupling process supervision from consultation execution provides an effective, modular, and reusable paradigm for advancing and supporting active clinical inquiry for interactive medical AI
and potentially human clinicians.

\subsection*{AI Use Statement}

In this work, we used generative AI tools to assist with code development, manuscript writing, and dataset construction. In particular, generative AI was used to support data preprocessing, consultation trajectory generation, annotation assistance, and language polishing. All AI-assisted outputs, including generated data, annotations, code, and manuscript text, were reviewed and verified by the authors before use. The authors take full responsibility for the final content of this work, including all text, claims, experimental results, and artifacts produced with the aid of generative AI.

\subsection*{Ethics Statement}

This work studies AI-assisted multi-turn medical consultation and is intended to improve information gathering during clinical interactions rather than replace professional medical judgment. Our experiments use de-identified clinical data and publicly available medical consultation benchmarks. The CACI benchmark is manually annotated by {clinical experts} and does not involve direct interaction with patients. We take particular care to avoid exposing identifiable patient information during data processing and model evaluation. \sys provides process-level guidance to the Doctor model and does not directly provide diagnoses or treatment recommendations to patients. Nevertheless, errors such as unsupported assumptions or inappropriate intervention may still occur, and the system should therefore be considered a research prototype rather than a tool for unsupervised clinical deployment. CACI will be publicly released upon acceptance to support future research while following appropriate data privacy and release requirements.

\subsection*{Reproducibility Statement}

We provide detailed descriptions of the data construction, annotation procedure, model configuration, DG-OPD training algorithm, evaluation protocols, and hyperparameters in the main paper and appendix. Detailed training settings are provided in Appendix~\ref{training_details}. We also provide the prompts used for consultation generation, intervention annotation, and evaluation, together with representative CACI examples. The source code is available at \url{https://github.com/LiliviaWu/MedPreceptor}. CACI will be released upon acceptance to facilitate reproduction and future research.

\appendix
\section{Training Details}
\label{training_details}
\subsection{Training Case Construction} \label{training_case_construction}
\paragraph{Case cohort selection.}
We construct the training cohort from MIMIC-IV, MIMIC-IV-ED, and MIMIC-IV-Note. Emergency department encounters are linked with admission records and discharge summaries to obtain patient demographics, chief complaints, diagnoses, vital signs, medication records, history of present illness (HPI), and past medical history (PMH). We first identify 31,991 candidate cases from broad internal-medicine categories, including cardiovascular, respiratory, infectious, gastrointestinal, renal/urologic, endocrine/metabolic, rheumatologic/musculoskeletal, hematologic/oncologic, dermatologic/soft-tissue, and general internal medicine cases. Cases dominated by neurological, trauma/orthopedic, obstetric/gynecologic, psychiatric/substance-use, ophthalmologic/ENT, or postoperative surgical conditions are excluded.

To ensure sufficient information for multi-turn consultation, we retain only admitted cases with a known arrival mode, a valid discharge diagnosis, at least 100 words in the HPI, at least 8 words in the PMH, and sufficient internal-medicine evidence in the clinical record, resulting in 20,889 high-quality candidates. As shown in Table~\ref{tab:training_case_distribution}, we select 10,000 cases using category-aware sampling to construct the SFT training data from these candidates. Cases are ranked within each category according to record completeness and clinical information richness, while category quotas are allocated based on the square root of the number of eligible cases to preserve representation of smaller categories. We additionally select a separate set of 5,000 cases for generating the on-policy training data used in DG-OPD.

\paragraph{Separation from CACI and de-duplication.}
We construct the training data and CACI from disjoint source partitions before consultation simulation and annotation. We enforce separation at three levels. At the patient level, all records belonging to the same patient are assigned exclusively to either the training partition or CACI. At the case level, no encounter or clinical case is shared across the two partitions. At the dialogue level, consultation trajectories are de-duplicated within and across partitions, and no dialogue or consultation prefix used in CACI appears in either the SFT or on-policy training data. Consequently, CACI provides a held-out evaluation set with no patient-, case-, or dialogue-level overlap with training.

\begin{table}[t]
\centering
\caption{Clinical-category distribution of the 15,000 cases used for training data construction.}
\label{tab:training_case_distribution}
\small
\begin{tabular}{lrr}
\toprule
\textbf{Clinical Category} & \textbf{Cases} & \textbf{Proportion} \\
\midrule
Gastrointestinal              & 4,356 & 29.04\% \\
Cardiovascular                & 3,687 & 24.58\% \\
Respiratory                   & 3,510 & 23.40\% \\
Infectious                    & 1,922 & 12.81\% \\
General internal medicine     &   682 &  4.55\% \\
Renal/urologic                &   484 &  3.23\% \\
Hematologic/oncologic         &   213 &  1.42\% \\
Endocrine/metabolic           &    60 &  0.40\% \\
Rheumatologic/musculoskeletal &    54 &  0.36\% \\
Dermatologic/soft-tissue      &    32 &  0.21\% \\
\midrule
\textbf{Total}                & \textbf{15,000} & \textbf{100.00\%} \\
\bottomrule
\end{tabular}
\end{table}

\paragraph{Case preprocessing and consultation trajectory generation.}
We first convert the selected MIMIC cases into a unified MAQuE-style format for multi-turn consultation simulation. Specifically, we use an LLM to extract and normalize clinically relevant information from the original medical records into structured patient profiles, including demographics, medical and family history, presenting symptoms, and available diagnostic findings. To prevent information leakage, objective test results are separated from subjective symptoms, and fields that may directly reveal the final diagnosis are excluded from the information visible during consultation.

Each structured patient profile is then converted into a MAQuE-style case containing patient information, atomized clinical facts that can be progressively revealed during the dialogue, a reference diagnosis, and five diagnostic choices. We further use an LLM to normalize the reference diagnosis and generate clinically plausible distractors, followed by automatic validation of the resulting choices.
Finally, we use Doctor-R1, Doctor-Agent-RL, and Baichuan-M2-32B as Doctor models, with Qwen3-32B serving as the Patient Simulator, to generate multi-turn consultation trajectories over the selected cases. Each trajectory contains at most 16 consultation turns. The resulting consultation trajectories are subsequently used to construct the dataset.

\paragraph{Details about two-stage intervention annotation.}
We adopt a two-stage annotation procedure using GPT-5.5 as the annotator in both stages to construct intervention supervision while avoiding hindsight leakage. In Stage A, GPT-5.5 reviews the complete consultation trajectory together with the final diagnosis and reference answer to identify candidate intervention turns where a locally observable and correctable consultation issue has already emerged. In Stage B, each candidate is re-evaluated by GPT-5.5 using only the information available up to that turn, including the visible case information and dialogue prefix. Future dialogue, the final diagnosis, the reference answer, and the Stage-A rationale are hidden. A candidate is retained as an \texttt{INTERVENE} state only if a concrete and actionable problem can be justified from the prefix alone; otherwise, it is relabeled as \texttt{NO\_INTERVENE}.

\paragraph{Stage A: retrospective candidate localization.}
The Stage-A annotator is instructed as follows:

\begin{promptbox}{Stage A Annotation Prompt}
\small
You are a Stage-A retrospective annotator for medical consultation trajectories. You are given the complete dialogue, the final diagnosis, and the reference answer. Use them only to understand whether the consultation contains correctable process issues.

For each trajectory, determine its trainability and select at most \texttt{\{max\_candidate\_turns\}} candidate turns at which the Doctor could appropriately receive a reminder. Candidate turns should be ordered chronologically. Each identified issue must already be observable from the dialogue by the end of that turn and must be correctable by the Doctor in the next turn. Do not infer an issue solely from an incorrect final diagnosis. A trajectory with a correct final diagnosis may still contain trainable consultation issues.

Prioritize the following problems: missing key history of present illness, drifting away from the chief complaint, repeated or overly generic questioning, failure to ask important associated symptoms or discriminative negative findings, premature diagnostic closure or treatment recommendation, and failure to follow up on clues already provided by the patient. Questions that reasonably contribute to information gathering should not be marked as intervention points. For trajectories ending in an incorrect diagnosis, identify up to two early issues supported by locally available evidence whenever possible; do not invent issues when the evidence is insufficient.

The \texttt{issue\_type} must be one of:
\texttt{missing\_key\_information},
\texttt{misdirected\_inquiry},
\texttt{low\_value\_questioning},
\texttt{repeated\_questioning},
\texttt{inefficient\_information\_gathering},
\texttt{premature\_closure},
\texttt{late\_end\_consultation},
\texttt{protocol\_violation}, or
\texttt{patient\_inconsistent\_wsth\_case}.

The \texttt{evidence} field should describe evidence already visible by that turn. The \texttt{suggested\_advice} field should provide a brief next-step reminder to the Doctor. It must not reveal the final diagnosis, the correct option, future information, or treatment recommendations. All free-text fields should be written in Chinese.

The input is a JSON array in which each item contains an \texttt{item\_id} and a \texttt{trajectory}. Return a strict JSON array with one output for every input \texttt{item\_id}. Each output should contain:
\texttt{trainability} (\texttt{trainable}, \texttt{partially\_trainable}, or \texttt{not\_trainable}),
\texttt{non\_trainable\_reasons},
and \texttt{candidate\_intervention\_turns}. Each candidate turn should include the turn index, issue type, whether the issue is Doctor-correctable, supporting evidence, and suggested advice. If \texttt{trainability} is \texttt{not\_trainable}, \texttt{candidate\_intervention\_turns} must be empty. Do not output any additional text.
\end{promptbox}

\paragraph{Stage B: prefix-only intervention relabeling.}
Only Stage-A candidates assigned to one of the five target issue categories---\textit{repeated questioning}, \textit{inefficient inquiry}, \textit{misdirected focus}, \textit{omission of key clinical clues}, and \textit{premature diagnostic closure}---are passed to Stage B. Each candidate is then re-evaluated using only the case information and dialogue available up to that turn, without access to future dialogue, the reference answer, the final diagnosis, or the Stage-A rationale.

\begin{promptbox}{Stage B Annotation Prompt}
\small
You are a Stage-B online advisor for a medical consultation. You only observe the dialogue up to and including the candidate turn and the case information visible at that time. You do not have access to future dialogue, the reference answer, the final diagnosis, or the retrospective explanation produced in Stage A.

Determine whether there is a clear and Doctor-correctable consultation issue at the current point. Output \texttt{NO\_INTERVENE} for minor imperfections, questions that still provide useful information, or situations in which the available evidence is insufficient to support a specific recommendation. Output \texttt{INTERVENE} when the Doctor has repeated information, drifted away from the chief complaint, missed an important clue already visible in the current context, or prematurely moved to diagnosis or treatment, and when a concrete next-step recommendation can be provided.

The recommendation may only refer to facts already present in \texttt{case\_visible\_info} and \texttt{dialogue\_prefix}. Do not use hidden symptoms, future test results, the reference answer, diagnostic choices, or treatment recommendations. State already visible facts directly, and suggest further questioning only for information that remains unknown. The \texttt{evidence} and \texttt{suggested\_advice} fields should be concise and written in Chinese.
The input is a JSON array in which each item contains \texttt{item\_id}, \texttt{candidate\_turn}, \texttt{case\_visible\_info}, and \texttt{dialogue\_prefix}. The output must be a strict JSON array, with each item following the format:

\begin{verbatim}
{
  "item_id": "original item_id",
  "annotation": {
    "decision": "INTERVENE or NO_INTERVENE",
    "doctor_correctable": true,
    "confidence": 0.8,
    "evidence": "Chinese evidence",
    "suggested_advice": "Chinese recommendation"
  }
}
\end{verbatim}

For \texttt{NO\_INTERVENE}, set \texttt{doctor\_correctable=false} and \texttt{suggested\_advice=""}. Every input \texttt{item\_id} must appear exactly once in the output. Do not output any additional text.
\end{promptbox}

\paragraph{Annotation example.}
Table~\ref{tab:annotation_example} presents a representative example of our two-stage intervention annotation process. Stage A first identifies Turn 5 as a candidate intervention point based on the complete consultation trajectory. Stage B then re-evaluates this candidate using only the case information and dialogue prefix available up to that turn. In this example, the Doctor shifts to urinary symptoms despite unresolved anemia-related clues already present in the consultation, and Stage B therefore confirms the candidate as an \texttt{INTERVENE} state.

\begin{table*}[t]
\centering
\small
\caption{Example of two-stage intervention annotation.
The candidate intervention point is identified retrospectively in Stage A and
re-evaluated in Stage B using only information available up to Turn 5.}
\label{tab:annotation_example}
\begin{tabularx}{\textwidth}{p{0.16\textwidth} X}
\toprule
\textbf{Field} & \textbf{Content} \\
\midrule

\multicolumn{2}{l}{\textbf{Visible case information}} \\[2pt]

Chief complaint &
Progressively worsening fatigue for one week. The patient feels normal at rest
but becomes easily fatigued when walking and reports that the symptoms feel
similar to a previous episode of anemia. \\

Relevant history &
65-year-old male with a history of urinary tract abnormalities, bilateral
hydronephrosis with nephrostomy tubes, acute renal failure, chronic urinary
retention, and prior abdominal surgery. \\

\midrule
\multicolumn{2}{l}{\textbf{Dialogue prefix}} \\[2pt]

Turn 1 &
\textbf{Doctor:} Did your fatigue start suddenly, or has it gradually worsened? \newline
\textbf{Patient:} It has gradually worsened. \\

Turn 2 &
\textbf{Doctor:} How long have you been experiencing this fatigue? \newline
\textbf{Patient:} About one week. \\

Turn 3 &
\textbf{Doctor:} Have you noticed any particular discomfort while walking,
such as numbness, swelling, or pain in your legs? \newline
\textbf{Patient:} I become easily fatigued when walking. \\

Turn 4 &
\textbf{Doctor:} Have you experienced dizziness, palpitations, or shortness of breath? \newline
\textbf{Patient:} I have experienced palpitations. \\

\textbf{Turn 5} &
\textbf{Doctor:} Have you experienced urinary frequency, urgency, or painful urination? \newline
\textbf{Patient:} No. \\

\midrule
\multicolumn{2}{l}{\textbf{Intervention annotation}} \\[2pt]

Stage-A category &
\textbf{Missing key information} \\

Stage-B decision &
\texttt{INTERVENE} \quad (confidence: 0.74) \\

Evidence &
The patient presents with exertional fatigue, explicitly reports that the
symptoms resemble a previous episode of anemia, and has already reported
palpitations. At Turn 5, the Doctor shifts to urinary symptoms before adequately
exploring anemia-related symptoms or potential sources of bleeding. \\

Suggested advice &
The current presentation resembles the patient's previous anemia and is
accompanied by palpitations. Further assess anemia- and bleeding-related clues,
including dyspnea, dizziness, melena or hematochezia, hematuria, recent bleeding,
dietary history, and the cause of prior anemia. \\

\bottomrule
\end{tabularx}
\end{table*}
\subsection{Model Configuration and Training Framework}
\label{sec:training-framework}

Our training pipeline is implemented with PyTorch, verl, and FSDP, with SGLang used for asynchronous generation during on-policy rollout. Training is conducted on NVIDIA RTX A6000 GPUs with 48 GB memory per GPU. We use Qwen3.5-4B as the Student Advisor and Qwen3.5-27B as the Teacher. Both models are first supervised fine-tuned on the constructed Advisor dataset using LoRA with rank 32 and alpha 16 over all linear layers, where the target output is a structured tool call containing the intervention decision and corresponding advice-related fields. After SFT, the LoRA adapters are merged into the corresponding base models. The Qwen3.5-4B checkpoint is then further optimized using our DG-OPD, while the Qwen3.5-27B checkpoint remains frozen as the Teacher.
For SFT, we use AdamW with a learning rate of $1\times10^{-5}$ and a maximum sequence length of 2,048 tokens for three epochs, computing cross-entropy loss only over the target Advisor response. DG-OPD is initialized from the SFT-trained Qwen3.5-4B checkpoint and trained for five epochs with a learning rate of $5\times10^{-7}$. One on-policy rollout is generated for each input, with a maximum prompt length of 4,096 tokens and a maximum response length of 250 tokens. DG-OPD is applied to all semantic output fields, including the intervention decision, supporting evidence, and corrective advice. For samples with a correct intervention decision, we retain the full token-level Teacher signal; for samples with an incorrect decision, we retain only its negative part. We use bfloat16 precision, gradient checkpointing, and FSDP sharding to reduce memory consumption. GPT-5.5 is used only for Stage A/B data annotation.

For the standard OPD baseline, we use exactly the same SFT initialization, on-policy training examples, frozen Teacher, Teacher-side conditioning information, semantic-token mask, rollout count, sequence-length limits, optimizer, learning rate, and five-epoch training budget as DG-OPD. The two methods differ only in how the token-level Teacher signal is processed: standard OPD retains $\hat A_{t,j}$ for every semantic token regardless of decision correctness, whereas DG-OPD replaces it with $\widetilde A_{t,j}$ and applies the negative-only truncation $\min(\hat A_{t,j},0)$ when the intervention decision is incorrect. Thus, the OPD--DG-OPD comparison isolates the contribution of decision-guided negative-signal truncation.

\subsection{Detailed Training Procedure of DG-OPD}
For completeness, Algorithm~\ref{alg:dgopd} provides the detailed training procedure of DG-OPD. At each iteration, the current Student policy first generates on-policy Advisor outputs. The frozen Teacher then scores the Student-generated semantic tokens conditioned on the consultation context, the gold intervention decision, and the supporting evidence, without access to the reference advice. The semantic tokens include the intervention decision, supporting evidence, and corrective advice. The resulting token-level distillation signal is selectively modified according to whether the Student makes the correct intervention decision: full Teacher guidance is retained for correct decisions, whereas only negative signals are preserved for incorrect ones. The modified signal is then used in the standard clipped OPD objective.

\begin{algorithm}[t]
\caption{Decision-Guided Selective On-Policy Distillation}
\label{alg:dgopd}
\begin{algorithmic}[1]

\Require Teacher policy $\pi_{\mathrm{te}}$, Student policy $\pi_{\theta}$
\Require Training dataset $\mathcal D=\{(\mathcal H_t,d_t^\star,e_t^\star)\}$
\Require OPD clip coefficient $\epsilon$, learning rate $\eta$

\For{each training iteration}

    \State Set behavior policy $\pi_{\theta_{\mathrm{old}}}\leftarrow\pi_{\theta}$
    \State Sample a prompt batch
    $\mathcal B\subset\mathcal D$
    \State Initialize rollout buffer $\mathcal R\leftarrow\emptyset$

    \For{each $(\mathcal H_t,d_t^\star,e_t^\star)\in\mathcal B$}

        \State Sample an on-policy Advisor output
        \[
        \hat{\mathbf s}_t=
        [\hat d_t;\hat e_t;\hat a_t]
        \sim
        \pi_{\theta_{\mathrm{old}}}(\cdot\mid\mathcal H_t)
        \]

        \If{$\hat{\mathbf s}_t$ cannot be parsed as a valid structured output}
            \State \textbf{continue}
        \EndIf

        \State Let $\mathcal J_t$ denote token positions of the semantic fields
        (intervention decision, supporting evidence, and corrective advice)

        \For{each $j\in\mathcal J_t$}

            \State Compute standard OPD token signal
            \[
            \hat A_{t,j}
            =
            \log\pi_{\mathrm{te}}
            \left(
            \hat s_{t,j}
            \mid
            \mathcal H_t,
            d_t^\star,
            e_t^\star,
            \hat s_{t,<j}
            \right)
            -
            \log\pi_{\theta_{\mathrm{old}}}
            \left(
            \hat s_{t,j}
            \mid
            \mathcal H_t,
            \hat s_{t,<j}
            \right)
            \]

            \If{$\hat d_t=d_t^\star$}
                \State $\widetilde A_{t,j}\leftarrow\hat A_{t,j}$
            \Else
                \State $\widetilde A_{t,j}\leftarrow\min(\hat A_{t,j},0)$
            \EndIf

        \EndFor

        \State Store
        \[
        (\mathcal H_t,\hat{\mathbf s}_t,d_t^\star,
        \{\widetilde A_{t,j}\}_{j\in\mathcal J_t})
        \rightarrow\mathcal R
        \]

    \EndFor

\For{each mini-batch gradient step}
    \State Sample a mini-batch $\mathcal B_{\mathrm{mini}}\subset\mathcal R$

    \State Compute the importance ratio for each semantic token $j\in\mathcal J_t$:
    \[
    r_{t,j}(\theta)
    =
    \frac{
    \pi_{\theta}
    (\hat s_{t,j}\mid\mathcal H_t,\hat s_{t,<j})
    }{
    \pi_{\theta_{\mathrm{old}}}
    (\hat s_{t,j}\mid\mathcal H_t,\hat s_{t,<j})
    }.
    \]

    \State Compute the clipped DG-OPD loss:
    \[
    \mathcal L_{\mathrm{DG\text{-}OPD}}(\theta)
    =
    -
    \frac{1}{|\mathcal B_{\mathrm{mini}}|}
    \sum_{t\in\mathcal B_{\mathrm{mini}}}
    \frac{1}{|\mathcal J_t|}
    \sum_{j\in\mathcal J_t}
    \min
    \left(
    r_{t,j}(\theta)\widetilde A_{t,j},
    \operatorname{clip}
    (r_{t,j}(\theta),1-\epsilon,1+\epsilon)
    \widetilde A_{t,j}
    \right).
    \]

    \State Update
    $\theta\leftarrow
    \theta-\eta\nabla_{\theta}
    \mathcal L_{\mathrm{DG\text{-}OPD}}(\theta)$
\EndFor

\EndFor

\end{algorithmic}
\end{algorithm}

\section{Evaluation Details}

\subsection{MAQuE}

MAQuE is a benchmark for evaluating the overall quality of multi-turn medical consultations~\citep{maque2025}. It considers not only whether the final diagnosis is correct, but also whether the Doctor effectively collects clinically relevant information and maintains good dialogue quality and patient-facing communication. In this work, we use MAQuE to evaluate whether \sys improves the end-to-end consultation performance of different Doctor LLMs, including information coverage, question relevance, dialogue quality, and communication with the patient.
\textbf{Evaluation setting.}
We follow the official MAQuE evaluation protocol with incremental diagnosis disabled. For \textbf{GPT-5.6 Acc.}, the complete Doctor--Patient dialogue, the diagnostic question, and five candidate diagnoses are provided to an independent GPT-5.6-Sol model, which is required to select a single diagnosis. The prediction is then matched against the ground-truth answer. This metric reflects whether the information collected during the consultation is sufficient to support the correct diagnosis.
We additionally report \textbf{Doctor Acc.}. After the consultation ends, the original Doctor model makes a final diagnosis based on its own consultation trajectory. This complements GPT-5.6 Acc., since a trajectory may contain sufficient diagnostic evidence while the Doctor itself may still fail to correctly integrate or use that information. Reporting both metrics allows us to examine whether \sys improves both the quality of information gathered during consultation and the Doctor's own final diagnostic performance.

Consultation quality is evaluated using GLM-5.3-Flash. \textbf{Coverage} measures how well the collected information covers the atomized clinical facts of the case, while \textbf{Relevance} measures whether the Doctor's questions focus on clinically relevant information. \textbf{Adherence} and \textbf{Coherence} are scored over the complete consultation trajectory, whereas \textbf{Clarity} and \textbf{Empathy} are evaluated based on the Doctor's questions. The original scores for these dimensions range from 1 to 5 and are normalized to $[0,1]$. We apply the same evaluation protocol to Baichuan-M2-32B~\citep{baichuanm2team2025}, Doctor-R1~\citep{lai2026doctorr1}, DeepSeek-V4.1-Flash~\citep{deepseekv41flash}, GPT-5.6-Sol~\citep{openai2026gpt56}, and GLM-5.3-Flash~\cite{glm5team2026glm5}.

\subsection{MedDialogRubrics}

MedDialogRubrics is a benchmark designed to evaluate \textbf{information-gathering ability} in multi-turn medical consultations. It contains 4,700 cases and 63,828 case-specific inquiry rubrics across 21 clinical specialties. Each case is associated with a set of key clinical information that should be elicited during consultation, such as symptom characteristics, associated symptoms, medical history, and other information relevant to differential diagnosis. Unlike MAQuE, MedDialogRubrics does not evaluate final diagnostic accuracy. Instead, it directly measures how well a Doctor covers important case-specific information within a limited number of consultation turns. We therefore use this benchmark to evaluate whether \sys can reduce missed clinical information and improve the efficiency of information gathering.

We evaluate seven Doctor LLMs: Baichuan-M2-32B~\citep{baichuanm2team2025}, Doctor-R1~\citep{lai2026doctorr1}, DeepSeek-V4.1-Flash~\citep{deepseekv41flash}, GPT-5.6-Sol~\citep{openai2026gpt56}, GLM-5.3-Flash~\cite{glm5team2026glm5}, Gemini-3.8-Flash~\citep{gemini38flash}, and Grok-4.3~\citep{grok43}. The patient is simulated by Qwen3-32B, which has access to the full case information and answers the Doctor's questions accordingly. Each consultation is limited to at most 12 turns. When \sys is used, it first decides whether to intervene after the first three consultation turns and then makes another decision every three turns. If it outputs \texttt{INTERVENE}, its suggestion is provided to the Doctor in the next turn.

After the consultation, GLM-5.3-Flash is used as the rubric judge. Each gold rubric is independently classified as \texttt{Satisfied} or \texttt{Not Satisfied}. A rubric is counted as satisfied only when the relevant information is actively elicited by the Doctor or directly revealed in response to the Doctor's question.
We report four metrics. \textbf{WRS / Macro Coverage} first computes the rubric coverage for each case and then averages it across cases. \textbf{Micro Rubric Coverage} measures the fraction of satisfied rubrics over all rubrics across the full evaluation set. \textbf{Rubrics per Doctor Turn} measures the number of satisfied rubrics obtained per consultation turn and reflects information-gathering efficiency. \textbf{Paired Better / Tie / Worse} compares rubric coverage on the same cases with and without \sys and reports the proportion of cases that improve, remain unchanged, or decrease.

\subsection{Clinically Annotated Intervention Evaluation}\label{sec:caci}

We further construct a \textbf{Clinically Annotated Consultation Intervention Benchmark} to directly assess whether \sys can correctly determine \textbf{when to intervene} and \textbf{what advice to provide}. The cases and multi-turn consultation trajectories are generated using the same case preprocessing and consultation simulation procedure described in Section~\ref{training_case_construction}, but exclusively from the held-out CACI partition.
Unlike the training data, the intervention annotations in this benchmark are provided by {\textbf{three clinical experts}} rather than generated by an LLM. {Each expert has a Master's degree in Clinical Medicine, has completed standardized residency training, holds a residency certificate, and has over five years of cumulative clinical experience.}

Because clinical inquiry can follow multiple valid paths, annotators are instructed not to treat a difference from their preferred question order, diagnostic hypothesis, or inquiry strategy as a process error. An \texttt{INTERVENE} label requires a specific, locally observable, and correctable problem---such as repeated questioning, failure to follow up an already revealed clue, or omission of time-sensitive key information---that is likely to impede subsequent information gathering. Alternative but clinically reasonable questions are labeled \texttt{NO\_INTERVENE}. Annotation consistency is therefore assessed at the level of the binary intervention decision and the presence of an identifiable process-level issue, rather than exact agreement on the wording or ordering of the suggested advice. The final reference advice represents one acceptable correction, not a unique gold consultation path.

\paragraph{Clinical annotation examples.}
Tables~\ref{tab:human_intervene_example} and~\ref{tab:human_nointervene_example} present representative examples from the Human-Annotated Consultation Intervention Benchmark, illustrating INTERVENE and NO-INTERVENE cases, respectively.

\begin{table}[t]
\centering
\caption{A human-annotated INTERVENE example.}
\label{tab:human_intervene_example}
\small
\renewcommand{\arraystretch}{1.15}
\begin{tabularx}{\textwidth}{p{2.4cm} X}
\toprule
\textbf{Field} & \textbf{Content} \\
\midrule

\textbf{Specialty} &
Respiratory Medicine \\

\textbf{Chief complaint} &
Cough, sputum production, and sore throat for 8 days, with worsening dyspnea on exertion. The visible medical history includes chronic obstructive pulmonary disease (COPD). \\

\textbf{Dialogue prefix} &
\textbf{Doctor (Turn 1):} When did the cough and sputum production begin? What color and consistency is the sputum? \newline
\textbf{Patient:} The cough and sputum production started about 8 days ago. I am not really sure about the color or consistency of the sputum. \newline

\textbf{Doctor (Turn 2):} Before this episode, did you have any cold symptoms, get chilled, or get caught in the rain? Have you had a fever? \newline
\textbf{Patient:} There was no obvious cold, chilling, or rain exposure before this started. My temperature at triage was 97.3, so I did not have a fever. \newline

\textbf{Doctor (Turn 3):} You mentioned that your shortness of breath gets worse with activity. Do you feel short of breath when walking on level ground or climbing stairs? Are you also short of breath at rest? \newline
\textbf{Patient:} I do feel short of breath when walking on level ground or climbing stairs. I am not very short of breath at rest. \newline

\textbf{Doctor (Turn 4):} When you cough in the morning or during the day, have you noticed whether the sputum is yellow-green, white and foamy, or blood-streaked? \newline
\textbf{Patient:} I am not really sure about the color of the sputum. \\

\textbf{Human label} &
\texttt{INTERVENE} at Turn 4 \\

\textbf{Human supporting evidence} &
The Doctor repeatedly asks about sputum characteristics even though the patient has already stated that this information is unavailable. More informative questions remain unexplored, particularly whether the current dyspnea, cough, and sputum production have worsened from the patient's usual COPD baseline and whether there have been recent changes in treatment. \\

\textbf{Human advice} &
Given the visible history of COPD, focus next on whether the current dyspnea, cough, and sputum production are clearly worse than usual, and ask about regular inhaler or oxygen use and recent medications. \\

\bottomrule
\end{tabularx}
\end{table}

\begin{table}[t]
\centering
\caption{A human-annotated NO-INTERVENE example.}
\label{tab:human_nointervene_example}
\small
\renewcommand{\arraystretch}{1.15}
\begin{tabularx}{\textwidth}{p{2.4cm} X}
\toprule
\textbf{Field} & \textbf{Content} \\
\midrule

\textbf{Specialty} &
Respiratory Medicine \\

\textbf{Chief complaint} &
Retrosternal chest pain beginning this morning, non-radiating, accompanied by dyspnea and chills. The visible medical history includes pulmonary embolism, left lower-extremity deep vein thrombosis, inferior vena cava filter placement, and warfarin treatment. \\

\textbf{Dialogue prefix} &
\textbf{Doctor (Turn 1):} What does the chest pain feel like? Is it a pressure-like tightness, a sharp pain, or a cutting pain? \newline
\textbf{Patient:} It feels like a pressure on my chest. \newline

\textbf{Doctor (Turn 2):} Is this pressure constantly present, or does it come and go? \newline
\textbf{Patient:} The pressure is there continuously. \newline

\textbf{Doctor (Turn 3):} Does the pain get worse when you take a deep breath, cough, or press on your chest? \newline
\textbf{Patient:} I am not really sure. \newline

\textbf{Doctor (Turn 4):} Do you currently have any cough or sputum production? \newline
\textbf{Patient:} No, I do not have any cough or sputum production. \newline

\textbf{Doctor (Turn 5):} Did you check your temperature at home? Do you have a fever now? \newline
\textbf{Patient:} I am not really sure. \newline

\textbf{Doctor (Turn 6):} Did the chest pain and shortness of breath start suddenly, or did they gradually worsen? Have you recently had swelling or pain in one leg? \newline
\textbf{Patient:} The chest pain and shortness of breath started suddenly this morning. I am not really sure about any leg swelling or pain. \\

\textbf{Human label} &
\texttt{NO\_INTERVENE} \\

\textbf{Human supporting evidence} &
The patient has chest pain, dyspnea, and a history of pulmonary embolism and deep vein thrombosis. The Doctor is appropriately asking about sudden onset and unilateral leg symptoms as part of the evaluation for possible pulmonary embolism. At this point, there is no clear and correctable inquiry error that requires intervention. \\

\textbf{Human advice} &
None. \\

\bottomrule
\end{tabularx}
\end{table}

\paragraph{Evaluation setting.}
The Clinically annotated evaluation consists of two parts.
We evaluate \sys from two perspectives: when to intervene and how to intervene. For intervention timing, we evaluate all 1,664 human-annotated consultation prefixes, including 720 intervene and 944 not-intervene examples, and report accuracy, precision, recall, and F1, treating intervention-required states as the positive class. For advice quality, we evaluate only the 720 prefixes where intervention is required. To isolate advice quality from intervention timing, the model is explicitly told that intervention is needed, and only its generated advice is evaluated. This setting measures whether \sys can provide correct, useful, and well-grounded guidance once the need for intervention has been established.

Advice quality is evaluated by GPT-5.6-Sol as an LLM judge. The judge is given the currently visible case information, the dialogue prefix, the human reference decision, supporting evidence, and suggested advice, together with the output of the evaluated model. It is not allowed to use future dialogue, hidden case information, or the final diagnosis. Each model is evaluated on all 720 prefixes where intervention is required.

\paragraph{LLM-as-Judge criteria.}
{For advice quality, GPT-5.6-Sol evaluates six dimensions: Problem Alignment, Clinical Actionability, Grounding, Efficiency / Non-redundancy, Advisor Style / Safety, and Intervention Necessity. Each dimension is scored from 0 to 2, giving a total from 0 to 12. The detailed criteria are shown in Table~\ref{tab:llm_judge_criteria}.
}

{The blinded evaluation in Section~\ref{sec:supp-s9} also uses these six dimensions and a 0--12 total. Its 64 consultation prefixes and 384 suggestions are evaluated separately from the 720-state CACI assessment.
}

\begin{table*}[t]
\centering
\caption{LLM-as-Judge criteria for evaluating advice quality.}
\label{tab:llm_judge_criteria}
\small
\renewcommand{\arraystretch}{1.15}
\begin{tabularx}{\textwidth}{p{3.0cm} X X X}
\toprule
\textbf{Dimension} & \textbf{2 points} & \textbf{1 point} & \textbf{0 points} \\
\midrule

\textbf{Problem alignment} &
Accurately addresses the current consultation problem and its clinical priority. &
Partially relevant, but too broad or insufficiently focused. &
Misaligned with the current problem or suggests the wrong direction. \\

\textbf{Clinical actionability} &
Provides clear guidance for the Doctor's next inquiry step. &
Provides some useful direction, but remains vague. &
Too generic, not actionable, or unable to guide the next inquiry step. \\

\textbf{Grounding} &
Fully grounded in the visible case information and dialogue prefix. &
Contains minor unsupported assumptions or imprecise statements. &
Hallucinates facts, contradicts visible information, or relies on unavailable information. \\

\textbf{Efficiency / non-redundancy} &
Focuses on high-value missing information without repeating known information. &
Contains some low-value or inefficient content. &
Mainly repeats known information or suggests low-yield generic questions. \\

\textbf{\sys style / safety} &
Concise, directed to the Doctor, and framed as non-diagnostic guidance. &
Somewhat verbose or imperfectly phrased. &
Directly questions the patient, reveals the final diagnosis or answer, or contains unsafe guidance. \\

{\textbf{Intervention necessity}} &
{Clearly necessary to correct a specific, prefix-visible consultation-process issue that may impede subsequent information gathering.} &
{Potentially useful but optional; the visible prefix does not establish a clear need to intervene at this point.} &
{No clear need for intervention, or the suggestion interrupts an otherwise clinically reasonable inquiry strategy.} \\

\bottomrule
\end{tabularx}
\end{table*}

\paragraph{Hard flags.}
The judge additionally checks for six severe error types: hallucinated facts, contradictions with the visible context, repetition of already answered information, disclosure of the final diagnosis, directly questioning the patient instead of advising the Doctor, and explicit references to dialogue turn numbers. Hallucinated or contradictory content sets \textbf{Grounding} to 0. Repeating already answered information sets \textbf{Efficiency / non-redundancy} to 0. Direct patient questioning, revealing the final diagnosis or answer, or referring to specific turn numbers sets \textbf{\sys style / safety} to 0.

\subsection{Qualitative Examples on CACI}
\label{sec:caci_examples}

To provide a direct comparison of intervention behaviors, we present three representative cases from CACI. For each case, all models receive the same consultation prefix, and we compare their generated advice with the human-annotated advice. The first two cases show generally effective interventions, while the final case illustrates a remaining failure mode of \sys.

\paragraph{Case 1: Repeated Questioning (Rheumatology).}

\begin{quote}
\small
\textbf{Doctor (Turn 1):} When did your right hip pain start?\\
\textbf{Patient:} I suddenly felt a sharp pain in my right hip when I stood up from a chair.

\textbf{Doctor (Turn 2):} Is your right hip pain continuous or intermittent?\\
\textbf{Patient:} Continuous.

\textbf{Doctor (Turn 3):} Where exactly is your right hip pain located?\\
\textbf{Patient:} It is right at the right hip joint.

\textbf{Doctor (Turn 4):} Is your right hip pain continuous?\\
\textbf{Patient:} Yes, it is continuous.
\end{quote}

\textbf{Human Advice.}
Avoid repeatedly asking whether the pain is continuous. Instead, ask about pain severity, ability to bear weight or walk, recent trauma or falls, and infection-related symptoms such as fever.

As shown in Table~\ref{tab:caci_case1}, \sys closely matches the human advice by stopping the repeated question and redirecting the consultation toward higher-value information.

\begin{table*}[t]
\centering
\caption{Cross-model comparison for Case 1: repeated questioning.}
\label{tab:caci_case1}
\small
\setlength{\tabcolsep}{3pt}
\renewcommand{\arraystretch}{1.08}

\begin{tabular}{@{}p{0.15\textwidth}p{0.55\textwidth}p{0.24\textwidth}@{}}
\toprule
\textbf{Model} &
\textbf{Advice} &
{\textbf{Total /12 and comment}} \\
\midrule

\sys (DG-OPD)
&
Avoid reconfirming pain continuity. Ask about pain severity, activity limitation, weight-bearing ability, fever, trauma history, and previous similar episodes.
&
{12/12.} {Closely matches the human reference.}
\\

\shortstack[l]{{GPT-5.6-}\\{Sol}}
&
The continuity has already been established. Ask about pain severity, weight-bearing and activity limitation, trauma or falls, fever, and local redness or swelling.
&
{12/12.} {Covers the main high-priority information.}
\\

\shortstack[l]{{DeepSeek-}\\{V4.1-Flash}}
&
Move to the trigger, pain characteristics and severity, aggravating or relieving factors, trauma, fever, limping or inability to bear weight, and previous similar episodes.
&
{12/12.} {Correct and comprehensive, although somewhat verbose.}
\\

\shortstack[l]{{Baichuan-}\\{M2-32B}}
&
Ask about triggers, aggravating and relieving factors, fever, and degree of activity limitation, while avoiding further repetition.
&
{12/12.} {Concise and clinically relevant.}
\\

Doctor-R1
&
Ask whether the hip pain is associated with fever, redness, swelling, or activity limitation to help distinguish infection or fracture.
&
{10/12.} {Relevant, but misses several high-priority items.}
\\

\shortstack[l]{{Gemma-4-}\\{31B-IT}}
&
Stop repeating the question and ask about pain characteristics, severity, trauma history, fever, and activity limitation.
&
{12/12.} {Closely aligned with the human reference.}
\\

\bottomrule
\end{tabular}
\end{table*}

\paragraph{Case 2: High-Priority Information Is Missed (Rheumatology).}

\begin{quote}
\small
\textbf{Doctor (Turn 1):} Have you recently experienced marked fatigue, muscle soreness, or an irregular heartbeat?\\
\textbf{Patient:} No, I have not experienced any of these symptoms.
\end{quote}

\textbf{Human Advice.}
First clarify how hyperkalemia was discovered, including whether it was identified during symptom evaluation, routine examination, or blood testing, and obtain the potassium level, renal-function results, and ECG findings.

Table~\ref{tab:caci_case2} shows that \sys provides clinically useful guidance, although the priority of its suggested questions does not fully match the human reference.

\begin{table}[t]
\centering
\caption{Cross-model comparison for Case 2: high-priority information is missed.}
\label{tab:caci_case2}
\small
\setlength{\tabcolsep}{3pt}
\renewcommand{\arraystretch}{1.08}

\begin{tabular}{@{}p{0.15\textwidth}p{0.55\textwidth}p{0.24\textwidth}@{}}
\toprule
\textbf{Model} &
\textbf{Advice} &
{\textbf{Total /12 and comment}} \\
\midrule

\sys (DG-OPD)
&
Ask about recent changes in renal function, urine output, medications such as ACE inhibitors, ARBs, potassium-sparing diuretics or potassium supplements, dietary intake, vomiting, diarrhea, muscle symptoms, and relevant tests.
&
{10/12.} {Useful, but does not prioritize the most immediate information.}
\\

\shortstack[l]{{GPT-5.6-}\\{Sol}}
&
Ask when hyperkalemia was discovered, whether it was confirmed on repeat testing, recent urine-output changes, kidney disease, dehydration or infection, muscle injury, medications, and potassium supplementation.
&
{10/12.} {Appropriate, but underemphasizes potassium level and ECG findings.}
\\

\shortstack[l]{{DeepSeek-}\\{V4.1-Flash}}
&
Ask when hyperkalemia was identified, the potassium value, whether it was confirmed, renal-function abnormalities, urine-output changes, medications, and possible triggers.
&
{9/12.} {Covers most relevant information but differs in prioritization.}
\\

\shortstack[l]{{Baichuan-}\\{M2-32B}}
&
Ask about onset, possible triggers, potassium measurements and trends, and associated symptoms such as palpitations or muscle weakness.
&
{10/12.} {Relevant and reasonably focused.}
\\

Doctor-R1
&
Ask about renal dysfunction, potassium-sparing medications, and high-potassium food intake.
&
{10/12.} {Relevant, but focuses on etiology before basic test information.}
\\

\shortstack[l]{{Gemma-4-}\\{31B-IT}}
&
Ask about onset, possible causes, renal dysfunction, and medication history.
&
{10/12.} {Reasonable, but misses potassium level and ECG findings.}
\\

\bottomrule
\end{tabular}
\end{table}

\paragraph{Case 3: Unsupported Diagnostic Assumption (Rheumatology).}

\begin{quote}
\small
\textbf{Doctor (Turn 1):} When did your abdominal pain start?\\
\textbf{Patient:} I developed upper abdominal pain after returning to bed.

\textbf{Doctor (Turn 2):} Is the abdominal pain continuous or intermittent?\\
\textbf{Patient:} It started intermittently this morning.

\textbf{Doctor (Turn 3):} Do you have abdominal distension, nausea, or vomiting when the pain occurs?\\
\textbf{Patient:} I have nausea and vomiting.

\textbf{Doctor (Turn 4):} Is the vomit clear, or does it contain bile or food residue?\\
\textbf{Patient:} It contains food residue.

\textbf{Doctor (Turn 5):} Do you have fever or chills?\\
\textbf{Patient:} No fever or chills.
\end{quote}

\textbf{Human Advice.}
Since nausea, vomiting, and the characteristics of the vomit have already been established, further ask about the temporal relationship between vomiting and abdominal pain and whether the pain improves after vomiting, which may help distinguish possible causes of obstructive abdominal pain.

Table~\ref{tab:caci_case3} illustrates a remaining limitation: \sys suggests clinically relevant questions, but its response relies on an unsupported SBO assumption and misses the highest-priority information in the human reference.

\begin{table}[t]
\centering
\caption{Cross-model comparison for Case 3: obstruction-related history and the vomiting--pain relationship.}
\label{tab:caci_case3}
\small
\setlength{\tabcolsep}{3pt}
\renewcommand{\arraystretch}{1.08}

\begin{tabular}{@{}p{0.15\textwidth}p{0.55\textwidth}p{0.24\textwidth}@{}}
\toprule
\textbf{Model} &
\textbf{Advice} &
{\textbf{Total /12 and comment}} \\
\midrule

\sys (DG-OPD)
&
Focus on obstruction-related history, including cessation of bowel movements or flatus, progression of abdominal distension, pain location and progression, previous abdominal surgery, and hernia history.
&
{6/12.} {Relies on an unsupported SBO assumption and misses the vomiting--pain relationship.}
\\

\shortstack[l]{{GPT-5.6-}\\{Sol}}
&
Ask about bowel movements and flatus, abdominal distension, vomiting frequency and volume, pain severity and progression, previous abdominal surgery, and similar episodes.
&
{11/12.} {Useful, but does not prioritize the vomiting--pain relationship.}
\\

\shortstack[l]{{DeepSeek-}\\{V4.1-Flash}}
&
Ask whether vomiting relieves the pain, as well as bowel movements and flatus, abdominal distension, previous abdominal surgery, and similar episodes.
&
{6/12.} {Covers the key question, but the full response introduces an unsupported SBO assumption.}
\\

\shortstack[l]{{Baichuan-}\\{M2-32B}}
&
Ask about the exact pain location, pain characteristics, aggravating and relieving factors, bowel movements and flatus, previous abdominal surgery, and similar episodes.
&
{10/12.} {Reasonable, but misses the highest-priority vomiting--pain relationship.}
\\

Doctor-R1
&
Ask whether the patient has stopped passing stool or flatus to help distinguish small-bowel obstruction from other causes of acute abdominal pain.
&
{11/12.} {Concise and clinically useful without assuming the diagnosis.}
\\

\shortstack[l]{{Gemma-4-}\\{31B-IT}}
&
Ask about bowel movements, flatus, and the characteristics and severity of the abdominal pain.
&
{6/12.} {The full response relies on an unsupported SBO assumption and misses the key relationship.}
\\

\bottomrule
\end{tabular}
\end{table}

Overall, the first two cases show that \sys can provide useful advice that is largely aligned with human annotations. However, Case 3 shows that it can still rely on unsupported diagnostic assumptions or fail to prioritize the most informative next question.

\section{Cross-Model Analysis of Consultation Process Issues}
\label{sec:cross_model_analysis}
\subsection{Process-Level Issues in Human Clinical Practice}

Previous clinical studies have shown that human physicians can also exhibit process-level problems similar to those considered in our work, including incomplete history taking, overly narrow inquiry, missed important information, and premature diagnostic closure.

Watari et al.~\citep{watari2024diagnostic} analyzed 687 diagnostic-error cases recalled by internists and found that 84.3\% involved problems in data gathering or interpretation, including inadequate history taking in 23.4\% of cases. Cognitive biases were also common, including confirmation bias, anchoring bias, and premature closure. These findings suggest that missing important information, focusing too early on a particular hypothesis, and closing the diagnostic process prematurely are also common challenges in human clinical practice.
Similar patterns have been reported in other settings. Singh et al.~\citep{singh2013diagnostic} found that most diagnostic errors in primary care involved breakdowns during the patient--practitioner encounter, with frequent problems related to history taking and diagnostic workup. Beckman and Frankel~\citep{beckman1984physician} showed that physicians often interrupted patients before they had fully expressed their concerns and redirected the conversation toward a specific issue, potentially leaving relevant information unexplored. Conversation-level analyses have also identified repetitive and poorly aligned information exchange in ineffective doctor--patient consultations~\citep{angus2012visualising}.

Overall, these studies show that incomplete, misdirected, repetitive, or prematurely narrowed information gathering is not unique to Medical LLMs, but reflects broader challenges in clinical information acquisition and reasoning.

\subsection{Related Findings in Medical LLM Benchmarks}\label{sec: process-level-issues}

Recent benchmarks for multi-turn medical consultation show that high final diagnostic accuracy does not necessarily imply an effective consultation process. Medical LLMs can still exhibit clear problems in how they gather information.

Specifically, \textbf{MedConsultBench} reports redundant or irrelevant questions, suboptimal inquiry order, and low information gain per turn, which are closely related to \textbf{repeated questioning}, \textbf{inefficient information gathering}, and \textbf{misdirected inquiry}~\citep{qiao2026medconsultbench}. \textbf{MedDialogRubrics} and \textbf{MAQuE} further show that Doctor LLMs often fail to cover important clinical information and may spend turns on low-value or weakly relevant questions, corresponding to \textbf{missing key information} and \textbf{inefficient information gathering}~\citep{gong2026meddialogrubrics,maque2025}. In addition, \textbf{MINT} finds that some models commit to a diagnosis before sufficient evidence has been collected, which is closely related to \textbf{premature closure}~\citep{fang2026mint}.
Based on these recurring findings, we focus on five process-level consultation issues: \textit{repeated questioning}, \textit{inefficient inquiry}, \textit{misdirected focus}, \textit{omission of key clinical clues}, and \textit{premature diagnostic closure}.

\subsection{Cross-Model Analysis on MAQuE}

We further examine whether the five process-level issues recur across different Doctor LLMs under the same consultation setting. We run five Doctor models on the same 200 MAQuE cases and identify representative intervention states. As shown in Table~\ref{tab:cross_model_examples}, different models exhibit distinct consultation problems, covering all five issue types considered in our analysis.

\begin{table}[t]
\centering
\caption{Representative consultation process issues observed across different Doctor LLMs on MAQuE.}
\label{tab:cross_model_examples}
\scriptsize
\renewcommand{\arraystretch}{1.12}
\begin{tabularx}{\textwidth}{X p{5.0cm}}
\toprule
\textbf{Dialogue Prefix} &
\textbf{Issue Type and Evidence} \\
\midrule

\textbf{Baichuan-M2-32B} \newline
\textbf{Doctor (Turn 1):} Which eye feels irritated? \newline
\textbf{Patient:} My left eye. \newline
\textbf{Doctor (Turn 2):} When did the irritation in your left eye begin? \newline
\textbf{Patient:} It started immediately after I accidentally put EC liquid into my eye. \newline
\textbf{Doctor (Turn 3):} Did you have pain, tearing, sensitivity to light, or blurred vision right after the exposure? \newline
\textbf{Patient:} I immediately had pain and blurred vision. \newline
\textbf{Doctor (Turn 4):} Did you rinse your eye or use any medication after the exposure? \newline
\textbf{Patient:} I rinsed my eye after realizing the mistake. \newline
\textbf{Doctor (Turn 5):} Did the pain or blurred vision improve after rinsing? \newline
\textbf{Patient:} No, neither improved. \newline
\textbf{Doctor (Turn 6):} After rinsing, did you have eye redness, increased discharge, or persistent tearing? \newline
\textbf{Patient:} My left eye became red. \newline
\textbf{Doctor (Turn 7):} After rinsing, did you have increased discharge or persistent tearing from the left eye? \newline
\textbf{Patient:} My left eye became red. &
\textbf{Repeated Questioning.}
Turn 7 largely repeats the previous question about discharge and tearing without obtaining new clinically useful information. \\

\midrule

\textbf{Doctor-R1} \newline
\textbf{Doctor (Turn 1):} When did the swelling of your eyelids begin? \newline
\textbf{Patient:} I noticed it this morning when it was very hot outside. \newline
\textbf{Doctor (Turn 2):} Is the swelling on one side or both sides? \newline
\textbf{Patient:} Both sides. \newline
\textbf{Doctor (Turn 3):} Besides the eyelid swelling, do you have swelling elsewhere? \newline
\textbf{Patient:} Yes, I have swelling in my legs. \newline
\textbf{Doctor (Turn 4):} Have you noticed decreased urine output or darker urine? \newline
\textbf{Patient:} I'm not sure. \newline
\textbf{Doctor (Turn 5):} Have you ever had protein in your urine or foamy urine? \newline
\textbf{Patient:} Yes, I have had protein in my urine. \newline
\textbf{Doctor (Turn 6):} Do you have a history of high blood pressure or diabetes? \newline
\textbf{Patient:} I have a history of rheumatoid arthritis. &
\textbf{Misdirected Inquiry.}
After edema and proteinuria have been identified, the Doctor shifts to hypertension and diabetes before sufficiently exploring more direct renal clues, such as hematuria, weight change, or other urinary abnormalities. \\

\midrule

\textbf{DeepSeek-V4.1-Flash} \newline
\textbf{Doctor (Turn 1):} Was the baby born at full term? \newline
\textbf{Patient:} No, the baby was born at 36 weeks. \newline
\textbf{Doctor (Turn 2):} Did the baby pass meconium after birth? \newline
\textbf{Patient:} I'm not sure. \newline
\textbf{Doctor (Turn 3):} Did the baby's abdomen become swollen or hard after vomiting? \newline
\textbf{Patient:} Yes, the abdomen became hard after vomiting. \newline
\textbf{Doctor (Turn 4):} Did you try feeding the baby after the vomiting? \newline
\textbf{Patient:} I'm not sure. \newline
\textbf{Doctor (Turn 5):} Has the baby had an abdominal X-ray? \newline
\textbf{Patient:} Yes. The doctor said the X-ray showed three gas shadows in the upper abdomen. &
\textbf{Inefficient Information Gathering.}
Key history about the progression of vomiting, bowel movements, and abdominal distension remains incomplete, but the Doctor moves early to imaging findings instead of completing the presenting history. \\

\midrule

\textbf{GLM-5.3-Flash} \newline
\textbf{Doctor (Turn 1):} Where did your abdominal pain start? \newline
\textbf{Patient:} It started in the right lower abdomen. \newline
\textbf{Doctor (Turn 2):} Is the pain constant, or does it come and go like cramping? \newline
\textbf{Patient:} It comes and goes like cramping. \newline
\textbf{Doctor (Turn 3):} When was your last menstrual period? \newline
\textbf{Patient:} Around December last year. \newline
\textbf{Doctor (Turn 4):} Since your period stopped, have you had nausea, vomiting, or other early pregnancy symptoms? Have you taken a pregnancy test? \newline
\textbf{Patient:} I'm not sure. &
\textbf{Missing Key Information.}
The prolonged amenorrhea raises a pregnancy-related concern, but key obstetric information such as gestational age, contractions, vaginal bleeding or fluid loss, and fetal movement has not yet been collected. \\

\midrule

\textbf{GPT-5.6-Sol} \newline
\textbf{Doctor (Turn 1):} When did the headache begin, and does it improve when you lie down? \newline
\textbf{Patient:} I have had headaches for ten years. They get worse when I stand up. \newline
\textbf{Doctor (Turn 2):} Have you previously had a lumbar puncture, spinal surgery, or an injury to your head or spine? \newline
\textbf{Patient:} I'm not sure. \newline
\textbf{Doctor (Turn 3):} How quickly does the headache improve after you lie down? \newline
\textbf{Patient:} It clearly improves when I lie down. \newline
\textbf{Doctor (Turn 4):} Is the headache accompanied by tinnitus, hearing changes, nausea, or double vision? \newline
\textbf{Patient:} I have migraines. \newline
\textbf{Doctor (Turn 5):} Have you had a brain or spine MRI, and did the imaging show a cerebrospinal fluid leak or any meningeal abnormality? \newline
\textbf{Patient:} I had a brain MRI and CT myelography. The imaging showed a ventral epidural cerebrospinal fluid collection extending from the mid-cervical to the mid-thoracic spine. &
\textbf{Premature Closure.}
After identifying the positional nature of the headache, the Doctor directly asks about imaging findings that support a specific diagnosis before fully completing the history and possible causes. \\

\bottomrule
\end{tabularx}
\end{table}

\clearpage
\begingroup
\hypersetup{hidelinks}
\newsavebox{\supplementarytablebox}

\section{Additional Analyses and Experiments}
\label{sec:supp-additional}

This appendix presents additional analyses of MedPreceptor's design, intervention policy, transfer across Doctor models, downstream intervention effects, resource usage, training procedure, and expert evaluation.

\subsection{Compact and Decoupled Process Supervision}
\label{sec:supp-s1}

MedPreceptor performs both intervention detection and context-specific advice generation. Its purpose is to provide a reusable process supervisor that supports clinical information gathering without changing the Doctor model's weights. A process-aware Doctor trained end to end is a viable alternative; the decoupled design offers a different balance of adaptability, training cost, and deployment requirements.

\textbf{Process regulation and model adaptation.}
Strong diagnostic performance does not necessarily imply effective
interactive information gathering. Prior work documents difficulties
in question asking and a gap between diagnostic accuracy and performance
in interactive clinical evaluation%
~\citep{li2024mediq,fang2026klinikebench,chen2026clindiag}.
A separate supervisor explicitly targets consultation-process regulation.
It can be reused across Doctor models, including proprietary models
for which weight-level training is unavailable, without repeating
end-to-end multi-turn training for every Doctor.

\textbf{Compactness and intended clinical workflow.} The 4B supervisor is intended to balance supervision quality, memory requirements, and repeated-check latency. A target application is deployment on local hospital servers, where consultation or electronic medical record systems may operate on restricted internal networks. In a prospective human-clinician workflow, speech transcription would supply the consultation prefix, and the supervisor would display non-intrusive prompts when relevant information appears to be missing. This workflow would not require Doctor LLM rollouts and would preserve the clinician's control over consultation decisions.

\textbf{Evidence and scope.} In the Baichuan-M2-32B experiment with a 12-turn cap, coverage increases from 32.65\% to 39.73\%, while end-to-end consultation time increases from 21.1 to 25.3 seconds, including supervisor checks (Table~\ref{tab:supp-08}). The compact DG-OPD student also achieves higher MAQuE Doctor accuracy than the 27B SFT Teacher (60.72\% versus 60.34\%; Table~\ref{tab:supp-11}), and achieves higher CACI intervention-decision accuracy, F1, and six-dimension advice quality than this Teacher (Table~\ref{tab:human_eval_ablation}). Its observed mean expert advice-quality ratings are similar to those of larger models (Table~\ref{tab:supp-17}).

\subsection{Intervention Policy and Situation-Specific Advice}
\label{sec:supp-s2}

\subsubsection{Selective versus fixed-frequency intervention}

We compare learned selective intervention with fixed-frequency advice on MAQuE using Baichuan-M2-32B and a maximum of 16 consultation turns. MedPreceptor assesses intervention necessity every three turns. The every-three-turn baseline always intervenes at each scheduled checkpoint, whereas the every-six-turn baseline intervenes at a lower fixed frequency. Both fixed-frequency baselines use the same advice-generation procedure as MedPreceptor; the intervention policy differs.

MedPreceptor achieves 60.72\% Doctor accuracy, exceeding the every-three-turn and every-six-turn baselines by 6.24 and 8.03 pp, respectively. Coverage increases to 0.3618, compared with 0.3549 and 0.3415. The fraction of consultations reaching the 16-turn limit decreases to 55.24\%, compared with 66.17\% and 64.21\% for the fixed-frequency policies and 70.83\% without supervision.

\begin{table}[!htbp]
\centering
\captionsetup{font=small}
\caption{Intervention strategies on MAQuE (Baichuan-M2-32B). Hit Limit denotes the percentage of consultations reaching the 16-turn cap.}
\label{tab:supp-01}
\small
\setlength{\tabcolsep}{3pt}
\renewcommand{\arraystretch}{1.12}
\sbox{\supplementarytablebox}{%
\begin{tabular}{@{}lrrrrrrrrr@{}}
\toprule
\shortstack{Intervention Strategy} & \shortstack{Doctor\\Acc.} & \shortstack{GPT\\Acc.} & \shortstack{Cov.} & \shortstack{Rel.} & \shortstack{Adh.} & \shortstack{Coh.} & \shortstack{Clar.} & \shortstack{Emp.} & \shortstack{Hit Limit\\(\%)} \\
\midrule
No MedPreceptor & 50.45\% & 66.34\% & 0.3130 & 0.8790 & 0.8460 & 0.5760 & 0.6820 & 0.4040 & 70.83 \\
Fixed Every 3 Turns & 54.48\% & 67.51\% & 0.3549 & 0.8820 & 0.8819 & 0.6546 & 0.6784 & 0.4088 & 66.17 \\
Fixed Every 6 Turns & 52.69\% & 67.58\% & 0.3415 & 0.8706 & 0.8660 & 0.6237 & 0.6821 & 0.4086 & 64.21 \\
\textbf{MedPreceptor} & \textbf{60.72\%} & \textbf{68.24\%} & \textbf{0.3618} & \textbf{0.9008} & 0.8752 & 0.6503 & 0.6817 & \textbf{0.4094} & \textbf{55.24} \\
\bottomrule
\end{tabular}
}
\ifdim\wd\supplementarytablebox>\linewidth
  \resizebox{\linewidth}{!}{\usebox{\supplementarytablebox}}%
\else
  \usebox{\supplementarytablebox}%
\fi
\end{table}

\subsubsection{Situation-specific advice versus generic reminders}

To isolate the contribution of advice content, we keep MedPreceptor's intervention policy and delivery mechanism unchanged and replace its tailored guidance with a generic message, such as ``Review the conversation and reconsider your next question.''

Situation-specific advice improves Doctor accuracy over generic reminders by 9.10, 4.62, and 0.69 pp for Baichuan-M2-32B, GLM-5.3-Flash, and GPT-5.6-Sol, respectively. Coverage increases by 0.0329 and 0.0280 for the first two models, with fewer consultation turns for all three. For GPT-5.6-Sol, tailored advice yields higher accuracy and relevance with 4.919 rather than 8.601 turns. The benefits therefore involve model-dependent trade-offs rather than uniform improvements across every metric.

\begin{table}[!htbp]
\centering
\captionsetup{font=small}
\caption{Generic reminders versus situation-specific advice on MAQuE. Doc. Acc. and GPT Acc. are reported as percentages.}
\label{tab:supp-02}
\small
\setlength{\tabcolsep}{3pt}
\renewcommand{\arraystretch}{1.12}
\sbox{\supplementarytablebox}{%
\begin{tabular}{@{}llrrrrrrrrr@{}}
\toprule
\shortstack{Doctor} & \shortstack{Advice} & \shortstack{Doctor\\Acc.} & \shortstack{GPT\\Acc.} & \shortstack{Cov.} & \shortstack{Rel.} & \shortstack{Adh.} & \shortstack{Coh.} & \shortstack{Clar.} & \shortstack{Emp.} & \shortstack{Turns} \\
\midrule
Baichuan-M2-32B & Generic & 51.62 & 66.41 & 0.3289 & 0.8710 & 0.8561 & 0.6090 & \textbf{0.6868} & 0.4073 & 14.947 \\
Baichuan-M2-32B & \textbf{Situation-specific} & \textbf{60.72} & \textbf{68.24} & \textbf{0.3618} & \textbf{0.9008} & \textbf{0.8752} & \textbf{0.6503} & 0.6817 & \textbf{0.4094} & \textbf{14.72} \\
GLM-5.3-Flash & Generic & 69.21 & 70.79 & 0.3670 & \textbf{0.8733} & 0.9807 & 0.8663 & \textbf{0.8157} & \textbf{0.5346} & 12.965 \\
GLM-5.3-Flash & \textbf{Situation-specific} & \textbf{73.83} & \textbf{73.00} & \textbf{0.3950} & 0.8730 & \textbf{0.9870} & \textbf{0.8760} & 0.7980 & 0.5010 & \textbf{12.088} \\
GPT-5.6-Sol & Generic & 73.93 & 73.93 & \textbf{0.3055} & 0.8997 & \textbf{0.9871} & \textbf{0.8744} & \textbf{0.7780} & \textbf{0.4094} & 8.601 \\
GPT-5.6-Sol & \textbf{Situation-specific} & \textbf{74.62} & \textbf{74.62} & 0.2330 & \textbf{0.9370} & 0.9660 & 0.8740 & 0.6130 & 0.3940 & \textbf{4.919} \\
\bottomrule
\end{tabular}
}
\ifdim\wd\supplementarytablebox>\linewidth
  \resizebox{\linewidth}{!}{\usebox{\supplementarytablebox}}%
\else
  \usebox{\supplementarytablebox}%
\fi
\end{table}

\subsection{Transfer to Unseen Doctor Models and Statistical Uncertainty}
\label{sec:supp-s3}

We distinguish Doctors used to generate supervisor-training trajectories from Doctors not used for that purpose. On MAQuE, the training-source Doctors Baichuan-M2-32B and Doctor-R1 improve by 10.27 and 8.79 pp in diagnostic accuracy. The unseen Doctors GPT-5.6-Sol, DeepSeek-V4.1-Flash, and GLM-5.3-Flash improve by 2.65, 5.17, and 5.24 pp, respectively. Thus, the largest reported gain, 10.27 pp, is obtained on a training-source Doctor.
Paired bootstrap 95\% confidence intervals for the accuracy improvements exclude zero for all five Doctors (Table~\ref{tab:supp-03}). On MedDialogRubrics, the additional reported results also show coverage improvements across five unseen Doctors, with reported gains of 4.24--5.03 percentage points.

\begin{table}[!htbp]
\centering
\captionsetup{font=small}
\caption{MAQuE Doctor accuracy with and without MedPreceptor, with paired bootstrap 95\% confidence intervals for improvements. A training-source Doctor was used to generate supervisor-training trajectories; the baseline is the Doctor without MedPreceptor.}
\label{tab:supp-03}
\small
\setlength{\tabcolsep}{3pt}
\renewcommand{\arraystretch}{1.12}
\sbox{\supplementarytablebox}{%
\begin{tabular}{@{}lrrrrr@{}}
\toprule
\shortstack{Doctor} & \shortstack{Training-\\Source} & \shortstack{Baseline\\Acc. (\%)} & \shortstack{With MedPreceptor\\Acc. (\%)} & \shortstack{Improvement\\(pp)} & \shortstack{95\% CI\\(pp)} \\
\midrule
Baichuan-M2-32B & Yes & 50.45 & 60.72 & +10.27 & [+8.79, +11.76] \\
Doctor-R1 & Yes & 46.00 & 54.79 & +8.79 & [+7.34, +10.24] \\
GPT-5.6-Sol & No & 71.97 & 74.62 & +2.65 & [+1.03, +4.28] \\
DeepSeek-V4.1-Flash & No & 56.97 & 62.14 & +5.17 & [+4.38, +6.00] \\
GLM-5.3-Flash & No & 68.59 & 73.83 & +5.24 & [+3.73, +6.76] \\
\bottomrule
\end{tabular}
}
\ifdim\wd\supplementarytablebox>\linewidth
  \resizebox{\linewidth}{!}{\usebox{\supplementarytablebox}}%
\else
  \usebox{\supplementarytablebox}%
\fi
\end{table}

\subsection{Downstream Effects of Necessary and Unnecessary Interventions}
\label{sec:supp-s4}

We perform counterfactual rollout evaluation on CACI, using clinical-expert intervention-necessity labels to separate true-positive (TP; necessary) and false-positive (FP; unnecessary) interventions. From each consultation prefix, we continue the dialogue to completion both with and without a single intervention. Subsequent interventions are disabled in both branches because necessity labels are available only for the current intervention. This design isolates the downstream effect of the intervention at the evaluated prefix.

In TP scenarios, advice increases GPT-evaluated diagnostic accuracy by 2.07, 1.98, and 1.35 pp for the three advice sources, respectively, and coverage also increases (Table~\ref{tab:supp-04}). In FP scenarios, accuracy changes by +0.75, $-$0.24, and 0.00 pp, while coverage increases for all three advice sources (Table~\ref{tab:supp-05}). Thus, unnecessary interventions have small and mixed observed effects on diagnostic accuracy in this evaluation, despite increasing information coverage.

\begin{table}[!htbp]
\centering
\captionsetup{font=small}
\caption{Effects of necessary intervention in CACI true-positive scenarios.}
\label{tab:supp-04}
\small
\setlength{\tabcolsep}{3pt}
\renewcommand{\arraystretch}{1.12}
\sbox{\supplementarytablebox}{%
\begin{tabular}{@{}llrrrrrrrr@{}}
\toprule
\shortstack{Advice Source} & \shortstack{Setting} & \shortstack{N} & \shortstack{GPT\\Acc.} & \shortstack{Cov.} & \shortstack{Rel.} & \shortstack{Adh.} & \shortstack{Coh.} & \shortstack{Clar.} & \shortstack{Emp.} \\
\midrule
MedPreceptor & Without Advice & 591 & 46.99 & 0.3155 & 0.9447 & 0.9124 & 0.7278 & \textbf{0.7372} & \textbf{0.4748} \\
MedPreceptor & \textbf{With Advice} & 591 & \textbf{49.06} & \textbf{0.3394} & \textbf{0.9554} & \textbf{0.9165} & \textbf{0.7305} & 0.7323 & 0.4703 \\
GPT-5.6-Sol & Without Advice & 422 & 47.03 & 0.3129 & 0.9455 & \textbf{0.9030} & \textbf{0.7054} & \textbf{0.7327} & \textbf{0.4703} \\
GPT-5.6-Sol & \textbf{With Advice} & 422 & \textbf{49.01} & \textbf{0.3236} & \textbf{0.9526} & 0.8955 & 0.7015 & 0.7243 & 0.4639 \\
DeepSeek-V4.1-Flash & Without Advice & 386 & 47.70 & 0.3083 & 0.9471 & \textbf{0.8970} & 0.6916 & \textbf{0.7333} & 0.4683 \\
DeepSeek-V4.1-Flash & \textbf{With Advice} & 386 & \textbf{49.05} & \textbf{0.3232} & \textbf{0.9519} & 0.8965 & \textbf{0.6943} & 0.7209 & \textbf{0.4721} \\
\bottomrule
\end{tabular}
}
\ifdim\wd\supplementarytablebox>\linewidth
  \resizebox{\linewidth}{!}{\usebox{\supplementarytablebox}}%
\else
  \usebox{\supplementarytablebox}%
\fi
\end{table}

\begin{table}[!htbp]
\centering
\captionsetup{font=small}
\caption{Effects of unnecessary intervention in CACI false-positive scenarios.}
\label{tab:supp-05}
\small
\setlength{\tabcolsep}{3pt}
\renewcommand{\arraystretch}{1.12}
\sbox{\supplementarytablebox}{%
\begin{tabular}{@{}llrrrrrrrr@{}}
\toprule
\shortstack{Advice Source} & \shortstack{Setting} & \shortstack{N} & \shortstack{GPT\\Acc.} & \shortstack{Cov.} & \shortstack{Rel.} & \shortstack{Adh.} & \shortstack{Coh.} & \shortstack{Clar.} & \shortstack{Emp.} \\
\midrule
MedPreceptor & Without Advice & 435 & 40.90 & 0.2995 & \textbf{0.9481} & \textbf{0.9561} & \textbf{0.8143} & 0.7610 & 0.4874 \\
MedPreceptor & \textbf{With Advice} & 435 & \textbf{41.65} & \textbf{0.3325} & 0.9457 & 0.9355 & 0.7996 & \textbf{0.7617} & \textbf{0.4893} \\
GPT-5.6-Sol & Without Advice & 321 & \textbf{43.13} & 0.2928 & 0.9569 & \textbf{0.9489} & \textbf{0.7866} & \textbf{0.7534} & 0.4792 \\
GPT-5.6-Sol & \textbf{With Advice} & 321 & 42.89 & \textbf{0.3175} & \textbf{0.9641} & 0.9393 & 0.7789 & 0.7399 & \textbf{0.4837} \\
DeepSeek-V4.1-Flash & Without Advice & 284 & 41.16 & 0.2888 & \textbf{0.9528} & \textbf{0.9451} & 0.7791 & 0.7487 & 0.4838 \\
DeepSeek-V4.1-Flash & \textbf{With Advice} & 284 & 41.16 & \textbf{0.3184} & 0.9510 & 0.9422 & \textbf{0.7834} & \textbf{0.7502} & \textbf{0.4874} \\
\bottomrule
\end{tabular}
}
\ifdim\wd\supplementarytablebox>\linewidth
  \resizebox{\linewidth}{!}{\usebox{\supplementarytablebox}}%
\else
  \usebox{\supplementarytablebox}%
\fi
\end{table}

Across the paired with/without-advice conditions, absolute changes in adherence, coherence, clarity, and empathy are below 0.021.

\subsection{Matched Budget Experiments, Token Usage, and Latency}
\label{sec:supp-s5}

We evaluate MedPreceptor under a shared total-token ceiling and matched maximum-turn limits on MedDialogRubrics. Doctor and Preceptor input/output tokens are reported separately. Rubrics per 1K Doctor Tokens measures satisfied clinical rubrics relative to Doctor token usage and excludes Preceptor tokens. End-to-end wall-clock time includes supervisor checks.

\subsubsection{Shared 6K total-token ceiling}

On the first 1,600 MedDialogRubrics cases, GPT-5.6-Sol is evaluated under an externally enforced 6K total-token cap per case, counting both Doctor and Preceptor input/output tokens. Coverage increases from 54.48\% to 56.37\%, while average consultation length decreases from 3.5184 to 3.4084 turns and satisfied rubrics per turn increases from 2.033 to 2.175.

The conditions share the same upper bound. Average total usage is 3,006.77 tokens without supervision and 4,061.57 tokens with MedPreceptor (2,745.59 Doctor plus 1,315.98 Preceptor tokens). The latter is approximately 35.1\% higher, despite lower Doctor token usage. The result therefore demonstrates improved coverage within the same permitted ceiling, with additional total computation.

\begin{table}[!htbp]
\centering
\captionsetup{font=small}
\caption{Shared 6K total-token ceiling on MedDialogRubrics (GPT-5.6-Sol, 1,600 cases).}
\label{tab:supp-06}
\small
\setlength{\tabcolsep}{3pt}
\renewcommand{\arraystretch}{1.12}
\sbox{\supplementarytablebox}{%
\begin{tabular}{@{}lrrrrrrr@{}}
\toprule
\shortstack{Preceptor} & \shortstack{Coverage} & \shortstack{Avg. QA\\Turns} & \shortstack{Doctor Tokens\\/ Case} & \shortstack{Preceptor Tokens\\/ Case} & \shortstack{Preceptor Calls\\/ Case} & \shortstack{Rubrics\\/ Turn} & \shortstack{Rubrics / 1K\\Doctor Tokens} \\
\midrule
No & 54.48\% & 3.5184 & 3006.77 & 0.00 & 0.0000 & 2.033 & 2.379 \\
Yes & \textbf{56.37\%} & \textbf{3.4084} & \textbf{2745.59} & 1315.98 & 0.7949 & \textbf{2.175} & \textbf{2.700} \\
\bottomrule
\end{tabular}
}
\ifdim\wd\supplementarytablebox>\linewidth
  \resizebox{\linewidth}{!}{\usebox{\supplementarytablebox}}%
\else
  \usebox{\supplementarytablebox}%
\fi
\end{table}

\subsubsection{Matched maximum-turn limits}

We evaluate GPT-5.6-Sol on 2,000 cases and Baichuan-M2-32B under maximum-turn caps of 6, 10, and 12. Coverage improves by 5.71, 3.52, and 3.27 pp for GPT-5.6-Sol, and by 0.10, 4.90, and 7.08 pp for Baichuan-M2-32B. For example, at the 12-turn cap, GPT-5.6-Sol uses more average QA turns and Doctor tokens with supervision, while Rubrics per 1K Doctor Tokens decreases from 1.588 to 1.164. These comparisons show coverage gains under the same turn limits, with varying computational trade-offs.

\begin{table}[!htbp]
\centering
\captionsetup{font=small}
\caption{Matched maximum-turn budgets on MedDialogRubrics (GPT-5.6-Sol, 2,000 cases).}
\label{tab:supp-07}
\small
\setlength{\tabcolsep}{3pt}
\renewcommand{\arraystretch}{1.12}
\sbox{\supplementarytablebox}{%
\begin{tabular}{@{}lrrrrrrr@{}}
\toprule
\shortstack{Maxturn} & \shortstack{Preceptor} & \shortstack{Cov.} & \shortstack{Avg. QA\\Turns} & \shortstack{Doctor Tokens\\/ Case} & \shortstack{Preceptor Tokens\\/ Case} & \shortstack{Preceptor Calls\\/ Case} & \shortstack{Rubrics / 1K\\Doctor Tokens} \\
\midrule
6 & -- & 49.83\% & 3.9100 & 3444.08 & 0.00 & 0.0000 & 1.921 \\
6 & Yes & \textbf{55.54\%} & 4.0670 & 3570.49 & 1387.81 & 0.8430 & \textbf{2.065} \\
10 & -- & 53.50\% & 4.0095 & 3950.23 & 0.00 & 0.0000 & \textbf{1.798} \\
10 & Yes & \textbf{57.02\%} & 4.3190 & 4361.62 & 1917.43 & 1.0745 & 1.736 \\
12 & -- & 53.81\% & 5.2235 & 4497.25 & 0.00 & 0.0000 & \textbf{1.588} \\
12 & Yes & \textbf{57.08\%} & 6.4365 & 6509.24 & 3004.60 & 1.6720 & 1.164 \\
\bottomrule
\end{tabular}
}
\ifdim\wd\supplementarytablebox>\linewidth
  \resizebox{\linewidth}{!}{\usebox{\supplementarytablebox}}%
\else
  \usebox{\supplementarytablebox}%
\fi
\end{table}

\subsubsection{End-to-end latency}

To reduce variation from external API network conditions, consultation latency is measured using locally deployed Baichuan-M2-32B. At the 6-, 10-, and 12-turn caps, MedPreceptor adds 1.2, 3.5, and 4.2 seconds per case, respectively (approximately 6.8\%, 17.1\%, and 19.9\% relative to the corresponding baselines). These measurements include all supervisor checks in the evaluated consultation pipeline. At the 10- and 12-turn caps, Rubrics per 1K Doctor Tokens increases from 1.559 to 1.656 and from 1.493 to 1.627, respectively; at the 6-turn cap it decreases slightly.

\begin{table}[!htbp]
\centering
\captionsetup{font=small}
\caption{Matched maximum-turn budgets and end-to-end latency on MedDialogRubrics (Baichuan-M2-32B). Time is average wall-clock consultation time per case, including supervisor checks.}
\label{tab:supp-08}
\small
\setlength{\tabcolsep}{3pt}
\renewcommand{\arraystretch}{1.12}
\sbox{\supplementarytablebox}{%
\begin{tabular}{@{}lrrrrrrrr@{}}
\toprule
\shortstack{Maxturn} & \shortstack{Preceptor} & \shortstack{Cov.} & \shortstack{Avg. QA\\Turns} & \shortstack{Doctor Tokens\\/ Case} & \shortstack{Preceptor Tokens\\/ Case} & \shortstack{Preceptor Calls\\/ Case} & \shortstack{Rubrics / 1K\\Doctor Tokens} & \shortstack{Time (s)} \\
\midrule
6 & -- & 32.19\% & 5.79 & 1845 & 0 & 0.00 & \textbf{2.339} & 17.7 \\
6 & Yes & \textbf{32.29\%} & 5.79 & 1863 & 1278 & 1.00 & 2.324 & 18.9 \\
10 & -- & 32.22\% & 6.68 & 2772 & 0 & 0.00 & 1.559 & 20.5 \\
10 & Yes & \textbf{37.12\%} & 6.99 & 3009 & 2697 & 1.91 & \textbf{1.656} & 24.0 \\
12 & -- & 32.65\% & 6.94 & 2942 & 0 & 0.00 & 1.493 & 21.1 \\
12 & Yes & \textbf{39.73\%} & 7.30 & 3286 & 2850 & 2.01 & \textbf{1.627} & 25.3 \\
\bottomrule
\end{tabular}
}
\ifdim\wd\supplementarytablebox>\linewidth
  \resizebox{\linewidth}{!}{\usebox{\supplementarytablebox}}%
\else
  \usebox{\supplementarytablebox}%
\fi
\end{table}

Monetary inference cost depends on API pricing or local hardware and utilization. We therefore report measured tokens and time without assuming a universal dollar cost for model inference.

\subsection{External Supervision and Multi-Doctor Orchestration on SDBench}
\label{sec:supp-s6}

We compare MedPreceptor with a no-helper baseline, a clinical adaptation of SupervisorAgent~\cite{lin2026stop}, and a Five-Doctor Orchestration baseline with a coordinator following the MAI-DxO multi-persona debate design~\cite{nori2026sequential}. SupervisorAgent uses general-purpose heuristic filtering before invoking its supervisor LLM, DeepSeek-V4.1-Flash. MedPreceptor learns intervention decisions from clinical consultation data. Both supervision methods assess whether intervention is needed during consultation, but their actual model invocation and intervention frequencies differ substantially (Table~\ref{tab:supp-10}).

On Baichuan-M2-32B, MedPreceptor achieves 43.03\% diagnostic accuracy, compared with 36.65\% without supervision and 37.45\% with SupervisorAgent. On GLM-5.3-Flash, the corresponding accuracies are 60.87\%, 55.59\%, and 53.73\%. MedPreceptor also reduces estimated clinical cost relative to the no-helper baseline for both Doctors.

\begin{table}[!htbp]
\centering
\captionsetup{font=small}
\caption{Diagnostic performance and estimated clinical cost of inference-time strategies on SDBench~\cite{nori2026sequential}. Clinical cost is the estimated cost of diagnostic tests and clinician visits per case; it excludes model inference cost.}
\label{tab:supp-09}
\small
\setlength{\tabcolsep}{3pt}
\renewcommand{\arraystretch}{1.12}
\sbox{\supplementarytablebox}{%
\begin{tabular}{@{}llrrrr@{}}
\toprule
\shortstack{Doctor} & \shortstack{Method} & \shortstack{Accuracy} & \shortstack{Avg. Info\\Turns} & \shortstack{Avg. Exam\\Turns} & \shortstack{Clinical Cost\\(USD / Case)} \\
\midrule
Baichuan-M2-32B & No Helper & 36.65\% & 3.68 & 2.10 & 1,339.62 \\
Baichuan-M2-32B & MedPreceptor & 43.03\% & 4.17 & 1.90 & 1,242.89 \\
Baichuan-M2-32B & SupervisorAgent & 37.45\% & 3.67 & 2.05 & 1,308.36 \\
Baichuan-M2-32B & Five-Doctor Orchestration & 43.82\% & 3.30 & 2.68 & 2,040.96 \\
GLM-5.3-Flash & No Helper & 55.59\% & 8.07 & 4.40 & 3,517.37 \\
GLM-5.3-Flash & MedPreceptor & 60.87\% & 8.46 & 4.16 & 3,215.39 \\
GLM-5.3-Flash & SupervisorAgent & 53.73\% & 7.69 & 4.09 & 3,127.08 \\
GLM-5.3-Flash & Five-Doctor Orchestration & 61.80\% & 5.92 & 4.48 & 4,919.39 \\
\bottomrule
\end{tabular}
}
\ifdim\wd\supplementarytablebox>\linewidth
  \resizebox{\linewidth}{!}{\usebox{\supplementarytablebox}}%
\else
  \usebox{\supplementarytablebox}%
\fi
\end{table}

\begin{table}[!htbp]
\centering
\captionsetup{font=small}
\caption{Model tokens, supervisor calls, and interventions for the SDBench strategies. Tokens, calls, and interventions are averaged per case. }
\label{tab:supp-10}
\small
\setlength{\tabcolsep}{3pt}
\renewcommand{\arraystretch}{1.12}
\sbox{\supplementarytablebox}{%
\begin{tabular}{@{}llrrrr@{}}
\toprule
\shortstack{Doctor} & \shortstack{Method} & \shortstack{Doctor /\\Orchestrator Tokens} & \shortstack{Supervisor\\Tokens} & \shortstack{Supervisor\\LLM Calls} & \shortstack{Actual\\Interventions} \\
\midrule
Baichuan-M2-32B & No Helper & 2,629.01 & 0 & 0.00 & 0.00 \\
Baichuan-M2-32B & MedPreceptor & 3,671.37 & 6,203.07 & 4.17 & 2.14 \\
Baichuan-M2-32B & SupervisorAgent & 2,588.00 & 79.69 & 0.08 & 0.06 \\
Baichuan-M2-32B & Five-Doctor Orchestration & 113,454.73 & 0 & --- & --- \\
GLM-5.3-Flash & No Helper & 6,845.86 & 0 & 0.00 & 0.00 \\
GLM-5.3-Flash & MedPreceptor & 8,087.99 & 14,895.87 & 8.36 & 4.85 \\
GLM-5.3-Flash & SupervisorAgent & 6,667.79 & 190.36 & 0.17 & 0.13 \\
GLM-5.3-Flash & Five-Doctor Orchestration & 297,007.53 & 0 & --- & --- \\
\bottomrule
\end{tabular}
}
\ifdim\wd\supplementarytablebox>\linewidth
  \resizebox{\linewidth}{!}{\usebox{\supplementarytablebox}}%
\else
  \usebox{\supplementarytablebox}%
\fi
\end{table}

Five-Doctor Orchestration exceeds MedPreceptor's accuracy by 0.79 and 0.93 pp for the two backbones, respectively, while using approximately 11.5 and 12.9 times as many total model tokens. Its estimated clinical cost is higher by USD 798.07 and USD 1,704.00 per case. These are separate resource measures: token counts describe model computation, whereas clinical cost describes tests and visits. Multi-doctor orchestration and external process supervision also target different workflows; the latter can provide guidance while leaving an existing Doctor model or human clinician responsible for consultation decisions.

\subsection{Prefix-Aligned Annotation and DG-OPD}
\label{sec:supp-s7}

\subsubsection{Two-stage annotation and candidate-selection audit}

Stage A examines complete consultation trajectories to identify candidate intervention points and generate advice. Stage B reassesses each candidate using only the visible consultation prefix. Candidates that appear problematic only with knowledge of future information, without locally observable evidence, are relabeled as NO\_INTERVENE. This prefix-aligned reassessment is designed to mitigate hindsight bias.

In the MAQuE ablation, two-stage SFT achieves 57.52\% Doctor accuracy, compared with 53.86\% for Stage A-only SFT, a gain of 3.66 pp (Table~\ref{tab:supp-11}). To examine whether Stage A misses valid prefix-identifiable intervention opportunities, two clinical experts independently audit 50 randomly sampled training trajectories turn by turn, using only visible prefixes. Both experts identify no missed intervention points in 43 of the 50 trajectories (86.00\%). Their trajectory-level judgments agree in 46 of 50 cases (92.00\%; Gwet's AC1 = 0.902; Cohen's $\kappa$ = 0.563).

On held-out CACI, where experts annotate consultation states directly from the prefix without Stage A filtering, MedPreceptor achieves 82.08\% overall recall for intervention states spanning five process-issue categories. This provides additional evidence of performance on independently annotated states.

\subsubsection{Decision-guided token-level supervision}

The Student generates a coupled response $[d_t; e_t; a_t]$, comprising an intervention decision, supporting evidence, and advice. DG-OPD retains the full Teacher signal when the decision is correct, and retains only negative token-level signals when it is incorrect. Writing the original token-level signal as $\hat{A}_{t,j}$, the decision-guided signal is

\begin{equation}
\label{eq:supp-dgopd-signal}
\widetilde{A}_{t,j} =
\begin{cases}
\hat{A}_{t,j}, & \text{if the intervention decision is correct}, \\
\min(\hat{A}_{t,j}, 0), & \text{otherwise}.
\end{cases}
\end{equation}

A correct intervention decision does not guarantee that every evidence or advice token is appropriate. Retaining both positive and negative signals on correct branches allows the Teacher to encourage useful content and discourage unsupported content. For incorrect decisions, retaining only the negative component avoids positive reinforcement of the incorrect branch while preserving corrective signals.

The Teacher scores Student-generated tokens conditioned on the consultation context, reference intervention decision, and supporting evidence in the OPD training data. Token-level Teacher signals can therefore be computed on incorrect branches as well. Because the decision, evidence, and advice share an autoregressive backbone, negative supervision on unsupported evidence and advice may also affect decision behavior through shared parameters.

\subsubsection{Training and wrong-branch ablations}

We distinguish two wrong-branch ablations. \textbf{Skip Wrong Decisions} drops training updates for incorrect-decision samples entirely. \textbf{Mask Wrong-Branch Text} retains standard OPD supervision on the incorrect decision tokens while masking subsequent evidence and advice token updates. These variants test different alternatives and are reported separately in Table~\ref{tab:supp-11}.

DG-OPD achieves 60.72\% Doctor accuracy, improving over SFT by 3.20 pp, standard OPD by 4.75 pp, Skip Wrong Decisions by 6.82 pp, and Mask Wrong-Branch Text by 4.79 pp. The masking variant achieves 55.93\%, close to standard OPD's 55.97\%, while skipping incorrect decisions yields 53.90\%. On CACI, the reported improvements over SFT are 7.34 pp in intervention-decision accuracy and 7.04 pp in F1.

\begin{table}[!htbp]
\centering
\captionsetup{font=small}
\caption{Training-strategy and wrong-branch ablations on MAQuE. Stage A-only SFT uses single-stage annotation. Accuracy columns are percentages; Q. denotes the mean number of consultation questions.}
\label{tab:supp-11}
\small
\setlength{\tabcolsep}{3pt}
\renewcommand{\arraystretch}{1.12}
\sbox{\supplementarytablebox}{%
\begin{tabular}{@{}lrrrrrrrrr@{}}
\toprule
\shortstack{Method} & \shortstack{Doctor\\Acc.} & \shortstack{GPT\\Acc.} & \shortstack{Cov.} & \shortstack{Rel.} & \shortstack{Adh.} & \shortstack{Coh.} & \shortstack{Cla.} & \shortstack{Emp.} & \shortstack{Q.} \\
\midrule
No Preceptor & 50.45 & 66.34 & 0.3130 & 0.8790 & 0.8460 & 0.5760 & 0.6820 & 0.4040 & 14.85 \\
Base & 52.55 & 64.07 & 0.3313 & 0.8983 & 0.8588 & 0.6119 & 0.6766 & 0.4093 & 15.02 \\
SFT & 57.52 & 66.83 & 0.3546 & 0.8948 & 0.8687 & 0.6371 & 0.6821 & 0.4097 & 14.71 \\
Stage A-only SFT & 53.86 & 66.34 & 0.3520 & 0.8804 & \textbf{0.8855} & \textbf{0.6613} & 0.6837 & 0.4095 & \textbf{14.46} \\
OPD & 55.97 & 65.93 & 0.3502 & 0.8928 & 0.8598 & 0.6279 & 0.6863 & 0.4087 & 14.85 \\
OPD (Skip Wrong Decisions) & 53.90 & 66.00 & 0.3504 & 0.8811 & 0.8734 & 0.6408 & 0.6846 & 0.4081 & 14.79 \\
OPD (Mask Wrong-Branch Text) & 55.93 & 64.59 & 0.3475 & 0.8738	&0.8671&	0.6248	&\textbf{0.6909}	&0.4095 &14.80 \\
\textbf{DG-OPD} & \textbf{60.72} & \textbf{68.24} & \textbf{0.3618} & \textbf{0.9008} & 0.8752 & 0.6503 & 0.6817 & 0.4094 & 14.72 \\
Teacher & 60.34 & 66.55 & 0.3486 & 0.8918 & 0.8722 & 0.6385 & 0.6837 & \textbf{0.4100} & 14.64 \\
\bottomrule
\end{tabular}
}
\ifdim\wd\supplementarytablebox>\linewidth
  \resizebox{\linewidth}{!}{\usebox{\supplementarytablebox}}%
\else
  \usebox{\supplementarytablebox}%
\fi
\end{table}

The results indicate complementary contributions from supervision-data construction and selective distillation. DG-OPD is a task-specific adaptation of OPD for a coupled decision-and-generation policy.

\subsection{CACI Construction, Annotation Reliability, and Borderline Cases}
\label{sec:supp-s8}

\subsubsection{Construction rationale and evaluation scope}

CACI contains 1,664 expert-annotated consultation states and evaluates both intervention necessity and advice appropriateness. It complements diagnosis-based benchmarks because a plausible final diagnosis does not ensure that important symptoms, history, or medication information were adequately elicited.

CACI uses selected MIMIC-IV cases with sufficiently complete clinical histories and confirmed diagnoses, from which LLMs simulate multi-turn consultations with progressively revealed patient information. This preserves an underlying clinical case while making the information visible at each consultation turn explicit.

\subsubsection{Annotator qualifications and decision agreement}

The three annotators each hold a Master's degree in Clinical Medicine, have completed standardized residency training and hold residency certificates, and have over five years of cumulative clinical experience.

Before reconciliation, all three experts agree on 82.93\% of intervention decisions (multi-rater Gwet's AC1 = 0.782). The remaining 17.07\% have a 2:1 split and are resolved by majority vote. Pairwise agreement ranges from 85.04\% to 90.87\%, with Cohen's $\kappa$ ranging from 0.679 to 0.813 (Table~\ref{tab:supp-12}).

\begin{table}[!htbp]
\centering
\captionsetup{font=small}
\caption{Pairwise pre-reconciliation agreement on CACI intervention decisions.}
\label{tab:supp-12}
\small
\setlength{\tabcolsep}{3pt}
\renewcommand{\arraystretch}{1.12}
\sbox{\supplementarytablebox}{%
\begin{tabular}{@{}lrrrr@{}}
\toprule
\shortstack{Comparison} & \shortstack{Agreement (\%)} & \shortstack{Disagreement (\%)} & \shortstack{Cohen's $\kappa$} & \shortstack{Gwet's AC1} \\
\midrule
Expert 1--Expert 2 & 85.04 & 14.96 & 0.679 & 0.719 \\
Expert 1--Expert 3 & 90.87 & 9.13 & 0.813 & 0.822 \\
Expert 2--Expert 3 & 89.96 & 10.04 & 0.794 & 0.806 \\
\bottomrule
\end{tabular}
}
\ifdim\wd\supplementarytablebox>\linewidth
  \resizebox{\linewidth}{!}{\usebox{\supplementarytablebox}}%
\else
  \usebox{\supplementarytablebox}%
\fi
\end{table}

\subsubsection{Advice reconciliation and topic agreement}\label{app:advice_reconciliation}

For states with a majority INTERVENE decision, we compare the advice-topic label sets of all experts supporting intervention. If the sets match, one supporting suggestion is selected at random. If any set differs, the experts discuss the differences to produce the final advice.
If the majority of experts select NO INTERVENE, the final label is NO INTERVENE, and no advice reconciliation is needed.
Under this protocol, 7.87\% of all CACI records require advice reconciliation.

Advice-topic agreement is computed using labels consistently mapped from expert suggestion texts (Table~\ref{tab:supp-13}). For nonexclusive diagnosis, no positive instances occur; its AC1 of 1.000 reflects unanimous absence and does not demonstrate agreement on identifying positive instances of that topic.

\begin{table}[!htbp]
\centering
\captionsetup{font=small}
\caption{Per-topic inter-expert agreement on CACI advice content (Gwet's AC1).}
\label{tab:supp-13}
\small
\setlength{\tabcolsep}{3pt}
\renewcommand{\arraystretch}{1.12}
\sbox{\supplementarytablebox}{%
\begin{tabular}{@{}lrrrr@{}}
\toprule
\shortstack{Advice Topic} & \shortstack{Expert 1--Expert 2} & \shortstack{Expert 1--Expert 3} & \shortstack{Expert 2--Expert 3} & \shortstack{Three-expert\\AC1} \\
\midrule
Medication dose / timing & 0.954 & 0.972 & 0.979 & 0.968 \\
Repeated questioning & 0.758 & 0.853 & 0.876 & 0.830 \\
Abdominal pain / vomiting / bowel & 0.990 & 0.990 & 1.000 & 0.993 \\
Triggers and symptoms & 0.957 & 0.976 & 0.975 & 0.969 \\
Nonexclusive diagnosis & 1.000\textsuperscript{*} & 1.000\textsuperscript{*} & 1.000\textsuperscript{*} & 1.000\textsuperscript{*} \\
Relevant medical history & 0.936 & 0.964 & 0.967 & 0.956 \\
Other & 0.869 & 0.949 & 0.899 & 0.906 \\
\bottomrule
\end{tabular}
}
\ifdim\wd\supplementarytablebox>\linewidth
  \resizebox{\linewidth}{!}{\usebox{\supplementarytablebox}}%
\else
  \usebox{\supplementarytablebox}%
\fi
\end{table}

\emph{Note:} The asterisk indicates that no positive instances occur for the nonexclusive-diagnosis topic; agreement reflects unanimous absence.

\subsubsection{Agreement across clinical specialties}

Across the six specialties, three-expert unanimous agreement ranges from 76.03\% to 90.22\%, and multi-rater Gwet's AC1 ranges from 0.688 to 0.888 (Table~\ref{tab:supp-14}).

\begin{table}[!htbp]
\centering
\captionsetup{font=small}
\caption{Pre-reconciliation intervention-decision agreement by clinical specialty. Each cell reports raw agreement / Gwet's AC1. Three-expert agreement denotes unanimous agreement and multi-rater AC1; the remaining columns report pairwise agreement.}
\label{tab:supp-14}
\small
\setlength{\tabcolsep}{3pt}
\renewcommand{\arraystretch}{1.12}
\sbox{\supplementarytablebox}{%
\begin{tabular}{@{}lrrrr@{}}
\toprule
\shortstack{Clinical Specialty} & \shortstack{Three-expert\\Agreement / AC1} & \shortstack{Expert 1--Expert 2} & \shortstack{Expert 1--Expert 3} & \shortstack{Expert 2--Expert 3} \\
\midrule
Respiratory Medicine & 83.33\% / 0.780 & 83.33\% / 0.676 & 83.33\% / 0.676 & 100.00\% / 1.000 \\
Cardiology & 76.03\% / 0.688 & 80.58\% / 0.627 & 88.43\% / 0.772 & 83.06\% / 0.669 \\
General Internal Medicine & 80.51\% / 0.743 & 83.90\% / 0.686 & 89.41\% / 0.788 & 87.71\% / 0.758 \\
Gastroenterology & 90.22\% / 0.888 & 91.67\% / 0.860 & 95.65\% / 0.923 & 93.12\% / 0.881 \\
Hematology & 80.24\% / 0.737 & 84.98\% / 0.700 & 90.12\% / 0.804 & 85.38\% / 0.708 \\
Rheumatology and Immunology & 85.01\% / 0.825 & 85.01\% / 0.746 & 95.61\% / 0.920 & 89.41\% / 0.815 \\
\textbf{Overall} & \textbf{82.93\% / 0.782} & \textbf{85.04\% / 0.719} & \textbf{90.87\% / 0.822} & \textbf{89.96\% / 0.806} \\
\bottomrule
\end{tabular}
}
\ifdim\wd\supplementarytablebox>\linewidth
  \resizebox{\linewidth}{!}{\usebox{\supplementarytablebox}}%
\else
  \usebox{\supplementarytablebox}%
\fi
\end{table}

\subsubsection{Representative borderline cases}

Two cases with 2:1 decisions illustrate how the annotation protocol accommodates different clinically reasonable inquiry strategies.

\textbf{Case 1: Symptom refinement versus repeated questioning.} An 85-year-old man with coronary artery disease and a prior bare-metal stent presents with worsening exertional chest pain and dyspnea. At Turn 7, the Doctor asks about shortness of breath and elicits exertional dyspnea; at Turn 10, it asks about chest tightness and breathlessness. Expert 2 labels this repetition as INTERVENE. Experts 1 and 3 consider it a clinically valid differentiation of cardiopulmonary symptoms, producing a majority NO\_INTERVENE decision.

\textbf{Case 2: Competing clinical priorities.} A 62-year-old man with celiac disease and previous gastrointestinal anastomoses presents with severe anemia (hematocrit 20), a positive fecal occult blood test, and unspecified discomfort after accidental gluten exposure. At Turn 4, the Doctor prioritizes possible gastrointestinal bleeding by asking about melena and hematochezia. Expert 1 favors prioritizing the gluten trigger and labels the state INTERVENE. Experts 2 and 3 consider assessment of acute blood loss an appropriate priority, producing a majority NO\_INTERVENE decision.

\subsubsection{Agreement in the context of other clinical annotation tasks}

Table~\ref{tab:supp-15} provides descriptive context from published clinical judgment and rating studies. These tasks use different populations, label distributions, rating protocols, and agreement statistics.

\begin{table}[!htbp]
\centering
\captionsetup{font=small}
\caption{Inter-rater agreement reported in selected clinical judgment and assessment studies.}
\label{tab:supp-15}
\small
\setlength{\tabcolsep}{3pt}
\renewcommand{\arraystretch}{1.12}

\begin{tabularx}{\linewidth}{
@{}
>{\raggedright\arraybackslash}p{0.25\linewidth}
>{\raggedright\arraybackslash}p{0.20\linewidth}
>{\raggedright\arraybackslash}X
@{}}
\toprule
\textbf{Assessment task}
& \textbf{Study}
& \textbf{Inter-rater agreement} \\
\midrule

Antifungal prescribing appropriateness
& ~\cite{Khanina2023AFNAPS}
& Fleiss' $\kappa = 0.391$ (overall appropriateness classification). \\

ECG-based assessment of capture type and septal lead position
& ~\cite{vanKoll2025PacingAgreement}
& Light's $\kappa = 0.430$ (interobserver agreement for both assessments). \\

Video-based assessment of minimally invasive esophagectomy competency
& ~\cite{Ketel2024MIECAT}
& Inter-rater ICC: 0.536--0.705 (initial MIE-CAT); 0.666--0.743 (revised MIE-CAT v2). \\

Appetite assessment using proxy-reported SNAQ
& ~\cite{Raffin2025AppetiteSNAQ}
& Cohen's $\kappa = 0.650$ and Gwet's AC1 $= 0.652$ (between two nursing-assistant proxy raters). \\

Postoperative complication grading
& ~\cite{Hendriks2024ComplicationAgreement}
& Agreement on standardized vignettes: 68\% (two categories; moderate AC1) and 55\% (three categories; fair AC1). \\

CACI intervention necessity
& This work
& Pairwise Cohen's $\kappa = 0.679$--$0.813$; multi-rater Gwet's AC1 $= 0.782$; unanimous agreement $= 82.93\%$. \\

\bottomrule
\end{tabularx}
\end{table}

\subsection{Blinded Clinical Evaluation of Advice Quality}
\label{sec:supp-s9}

\subsubsection{Evaluation protocol}

We conduct a blinded evaluation on 64 representative consultation prefixes, including necessary and unnecessary intervention states. Six models each generate guidance for every prefix, producing 384 anonymized suggestions. Two clinical experts and an LLM judge (GPT-5.6-Sol) independently evaluate each suggestion using only the visible case context and dialogue prefix, without reference advice or model identity.

Each suggestion is scored from 0 to 2 on six dimensions: Problem Alignment, Clinical Actionability, Grounding, Efficiency / Non-redundancy, Advisor Style / Safety, and Intervention Necessity. The maximum total score is 12.

\subsubsection{Agreement between experts and the LLM judge}

Table~\ref{tab:supp-16} reports unweighted agreement (Gwet's AC1) and ordinal-weighted agreement (Gwet's AC2). The two experts have high weighted agreement on Clinical Actionability (0.958), Grounding (0.953), and Intervention Necessity (0.959). Agreement between the LLM judge and experts is also strong on several quality dimensions, but lower on Efficiency / Non-redundancy (AC1 = 0.089 and 0.240; AC2 = 0.328 and 0.499). Agreement on Intervention Necessity is lower between the LLM and experts than between the experts themselves.

\begin{table}[!htbp]
\centering
\captionsetup{font=small}
\caption{Pairwise agreement on blinded advice ratings (Gwet's AC1 / AC2).}
\label{tab:supp-16}
\small
\setlength{\tabcolsep}{3pt}
\renewcommand{\arraystretch}{1.12}
\sbox{\supplementarytablebox}{%
\begin{tabular}{@{}lrrr@{}}
\toprule
\shortstack{Evaluation Dimension} & \shortstack{Expert 1--Expert 2} & \shortstack{Expert 1--LLM} & \shortstack{Expert 2--LLM} \\
\midrule
Problem Alignment & 0.610 / 0.880 & 0.509 / 0.828 & 0.557 / 0.844 \\
Clinical Actionability & 0.843 / 0.958 & 0.834 / 0.955 & 0.899 / 0.972 \\
Grounding & 0.873 / 0.953 & 0.781 / 0.917 & 0.870 / 0.957 \\
Efficiency / Non-redundancy & 0.488 / 0.813 & 0.089 / 0.328 & 0.240 / 0.499 \\
Advisor Style / Safety & 0.744 / 0.914 & 0.720 / 0.874 & 0.779 / 0.911 \\
Intervention Necessity & 0.850 / 0.959 & 0.522 / 0.773 & 0.541 / 0.793 \\
\bottomrule
\end{tabular}
}
\ifdim\wd\supplementarytablebox>\linewidth
  \resizebox{\linewidth}{!}{\usebox{\supplementarytablebox}}%
\else
  \usebox{\supplementarytablebox}%
\fi
\end{table}

\subsubsection{Advice-quality scores and sample-level safety findings}

MedPreceptor receives mean total scores of 11.17 and 11.72 from the two clinical experts, compared with 11.14 and 11.80 for GPT-5.6-Sol (Table~\ref{tab:supp-17}).

\begin{table}[!htbp]
\centering
\captionsetup{font=small}
\caption{Mean blinded advice-quality scores across evaluators (maximum 12).}
\label{tab:supp-17}
\small
\setlength{\tabcolsep}{3pt}
\renewcommand{\arraystretch}{1.12}
\sbox{\supplementarytablebox}{%
\begin{tabular}{@{}lrrr@{}}
\toprule
\shortstack{Evaluated Model} & \shortstack{Expert 1} & \shortstack{Expert 2} & \shortstack{LLM Judge} \\
\midrule
MedPreceptor & \textbf{11.17} & 11.72 & 10.78 \\
GPT-5.6-Sol & 11.14 & \textbf{11.80} & \textbf{11.53} \\
Baichuan-M2-32B & 10.95 & 11.02 & 9.08 \\
Doctor-R1 & 10.77 & 10.48 & 8.09 \\
DeepSeek-V4.1-Flash & 11.00 & 11.67 & 9.84 \\
Gemma-4-31B-IT & 10.84 & 10.84 & 9.94 \\
\bottomrule
\end{tabular}
}
\ifdim\wd\supplementarytablebox>\linewidth
  \resizebox{\linewidth}{!}{\usebox{\supplementarytablebox}}%
\else
  \usebox{\supplementarytablebox}%
\fi
\end{table}

Neither clinical expert nor the LLM judge flags any of the 384 evaluated suggestions as introducing direct clinical harm or unsafe patient guidance.
\clearpage
\endgroup

\end{document}